\documentclass[10pt,twocolumn,letterpaper]{article}

\usepackage[pagenumbers]{cvpr} 

\usepackage{booktabs}
\usepackage{blindtext}
\usepackage{lipsum}
\usepackage{pifont}
\usepackage{multirow}
\usepackage{amssymb}
\usepackage{relsize}
\usepackage{amsmath}
\usepackage{placeins}
\usepackage{xcolor}
\usepackage{url}
\usepackage{graphicx}
\usepackage{caption}
\usepackage[table]{xcolor}

\usepackage{algorithm}
\usepackage{algpseudocode}
\usepackage{placeins}

\usepackage{tikz}

\usepackage{tabularx}
\usepackage{array}
\usepackage{hhline}
\usepackage[table]{xcolor}
\usepackage{colortbl}
\usepackage{tcolorbox}

\newcommand{\paragrapht}[1]{\vspace{-14pt}\paragraph{#1}}

\definecolor{blue}{HTML}{e8f0f8}

\newcommand{\ourstitle}{Seeing Motion from the Right Perspective: Improving MLLMs with Question-Aligned Relative Trajectories for 4D Understanding}
\newcommand{\ours}{Quartet4D\xspace}
\newcommand{\groundingmodule}{grounding module\xspace}
\newcommand{\trajectoryqa}{Trajectory-QA MLLM\xspace}
\newcommand{\ourdataset}{\ours-Train\xspace}
\newcommand{\ourval}{\ours-Val\xspace}

\providecommand{\blfootnote}[1]{%
  \begingroup
  \renewcommand{\thefootnote}{}%
  \footnote{#1}%
  \addtocounter{footnote}{-1}%
  \endgroup
}

\definecolor{trajcell}{HTML}{F0F3F7}
\definecolor{trajheader}{HTML}{E1E7EF}
\definecolor{groundblue}{HTML}{7299CC}
\definecolor{groundpurple}{HTML}{9273D1}
\definecolor{schemaheader}{HTML}{E5E9EF}
\definecolor{schemabluebg}{HTML}{EDF3F9}
\definecolor{schemapurplebg}{HTML}{F1EDF8}
\definecolor{schemacell}{HTML}{E8E8E8}
\definecolor{schemablue}{HTML}{416FA8}
\definecolor{schemapurple}{HTML}{7352AD}

\definecolor{targetbg}{HTML}{FCEBDB}
\definecolor{targetfg}{HTML}{E66B16}
\definecolor{originbg}{HTML}{EAF3F8}
\definecolor{originfg}{HTML}{216BB2}
\definecolor{orientbg}{HTML}{EEE7F8}
\definecolor{orientfg}{HTML}{8050D5}

\definecolor{cvprblue}{rgb}{0.21,0.49,0.74}
\usepackage[pagebackref,breaklinks,colorlinks,allcolors=cvprblue]{hyperref}

\def\confName{CVPR}
\def\confYear{2027}

\title{\ourstitle}

\author{
Woojeong Jin$^{1*}$\qquad
Ho-Deok Jang$^{2}$\qquad
Inwoong Lee$^{2}$\qquad
Taeoh Kim$^{2}$\qquad
Dongyoon Wee$^{2}$\qquad\\
Minho Shim$^{2\dagger}$\qquad
Seungryong Kim$^{1\dagger}$\qquad\\[10pt]
KAIST AI$^1$ \qquad NAVER Cloud$^2$\\[10pt]
Project page: \url{https://cvlab-kaist.github.io/Quartet4D}
}

\begin{document}

\twocolumn[{
\renewcommand\twocolumn[1][]{#1}%

\maketitle

\begin{center}
\includegraphics[width=\textwidth]{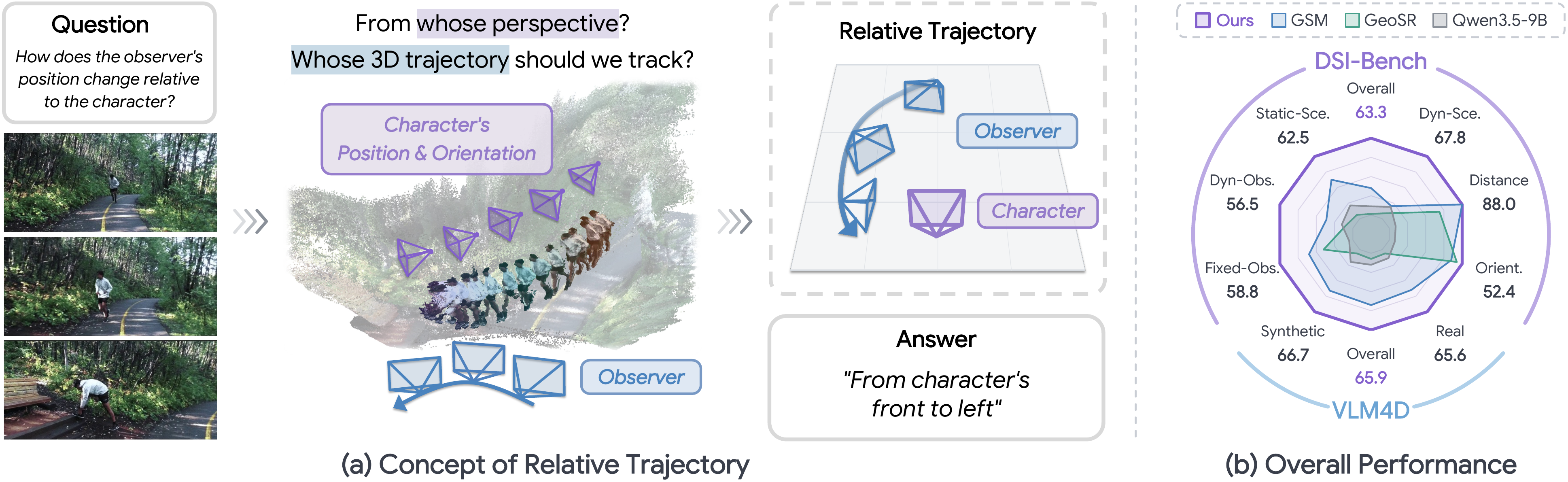}
\captionof{figure}{
\textbf{Seeing motion from the right perspective.}
The same 3D motion can be interpreted differently depending on the perspective required by the question.
We represent motion through \textbf{question-aligned relative trajectories}, which incorporate this perspective directly into the motion itself, helping MLLMs learn to interpret and use 3D trajectories for 4D QA.
Experimental results on DSI-Bench~\cite{DSI-Bench} and VLM4D~\cite{VLM4D} demonstrate that learning to use this question-aligned motion evidence improves MLLMs' 4D understanding.
}
\label{fig:teaser}
\end{center}
}]  

\blfootnote{$^{\dagger}$\,Co-corresponding authors.}
\blfootnote{$^{*}$\,Work done during an internship at NAVER Cloud.}

\begin{abstract}
Understanding motion and evolving spatial relationships in 3D remains challenging for multimodal large language models (MLLMs).
3D trajectories provide explicit motion evidence for such 4D understanding, but from whose motion and which perspective should MLLMs see?
Our controlled study shows that providing world coordinate trajectories yields only limited gains in 4D question answering (QA).
Expressing the same motion from the perspective aligned with the question, however, substantially improves the performance.
This finding motivates \textbf{\ours}, a framework that constructs and learns to use \textbf{question-aligned relative trajectories} for 4D QA.
Its \groundingmodule identifies the target and required perspective for trajectory construction, while \trajectoryqa uses the resulting motion evidence to answer questions.
Experiments on DSI-Bench and VLM4D demonstrate consistent improvements over geometry-enhanced models.
These gains show that expressing motion directly from the question's perspective helps MLLMs learn to digest 3D trajectory evidence more effectively for 4D QA.
\end{abstract}
    
\section{Introduction}

Understanding dynamic visual environments requires reasoning about how objects move, change orientation, and interact in 3D space over time.
This capability, commonly referred to as 4D understanding, remains challenging for multimodal large language models (MLLMs)~\cite{VLM4D,DSI-Bench,MLLM-4D}.
In 2D video observations, object and camera motion are entangled, so apparent changes in object positions and distances between them do not directly reveal how the scene evolves in 3D~\cite{4DP-QA}.
MLLMs must therefore infer the underlying 3D motion of objects and the camera and how their spatial relationships change over time.

3D trajectories, which describe the positions of objects and the camera in 3D space over time, provide explicit motion evidence for such reasoning.
These position sequences support measurements of displacement, speed, and distances between entities, providing a geometric basis for 4D understanding~\cite{DSR-Suite,MASS,DynTrace}.
However, the same 3D motion can differ in speed relative to a moving camera or the scene, while directions like left and forward depend on the reference orientation.
The reference position and orientation thus define the origin and axes of \textit{reference coordinate system}, specifying the perspective from which a trajectory describes motion.
In 4D QA, it is the \textit{question} that determines such perspective.
We therefore ask, \textit{``How should a question guide the expression of 3D trajectories so that MLLMs can learn to digest motion evidence for 4D QA?''}.

Prior works emphasize question-relevant geometry for 4D reasoning, but primarily focus on where to attend within geometric features and how strongly to incorporate them~\cite{DSR-Suite,GeoSR,DynThinker}.
Other approaches provide motion descriptions or trajectory visualizations as reasoning evidence~\cite{MASS, DynTrace}.
These approaches primarily use the question to select which target to track, while the question also specifies the reference position and orientation that determine how the target's motion should be expressed.
We express the target’s trajectory relative to these question-aligned references, incorporating the required perspective directly into the motion evidence from which MLLMs learn to answer the question.

Questions about the same video can require different reference positions and orientations that vary over time or remain fixed at a particular moment~\cite{DSR-Suite,GCA}.
We call a trajectory expressed in the resulting question-aligned coordinate system a \textbf{relative trajectory}.
In Fig.~\ref{fig:teaser}, the camera is the \textit{target} whose motion is interpreted from the character's \textit{perspective}.
The character's position defines the reference origin, while its facing direction defines the reference orientation, establishing directions such as right and forward.
Thus, the relative trajectory directly expresses the camera's motion from the character's perspective, making the answer \textit{``from the character's front to left''}.

Through our controlled study, we examine whether relative trajectories make motion evidence more useful for QA learning (Sec.~\ref{sec:motivation}).
We compare the same 3D trajectories expressed in question-aligned and fixed world coordinate systems, the latter defined independently of the question.
Relative trajectories yield substantial gains, while world trajectories remain close to the baseline without any trajectory.
These results suggest that MLLMs struggle to learn to interpret world-coordinate motion from the question's perspective.
Making this perspective explicit in the trajectory representation enables more effective use of the same geometric evidence for QA learning.

Motivated by the need for relative trajectories, we introduce \textbf{\ours}, a framework that constructs \textbf{question-aligned relative trajectories} and learns to use this motion evidence for 4D question answering.
Constructing these inputs requires grounding the target and perspective specified by the question in the video.
Grounding module therefore identifies the target and the reference position and orientation, including whether each reference changes over time or remains fixed.
These predictions guide the transformation of estimated world trajectories into relative trajectories.
\trajectoryqa then learns, through QA training, to use the resulting trajectories alongside the video and question to generate the answer.

Our evaluations and analyses show that expressing trajectories from the question's perspective helps MLLMs use motion geometry more effectively for 4D reasoning.
With matched backbones and training data, \ours outperforms both supervised fine-tuning (SFT) and geometry-enhanced baselines~\cite{GeoSR, DSR-Suite} on DSI-Bench~\cite{DSI-Bench} and VLM4D~\cite{VLM4D}.
Fine-grained analyses further reveal how world and relative trajectories differ in their usefulness across and within question categories.
These results demonstrate the effectiveness of our framework for 4D understanding.

Our main contributions are as follows:
\begin{itemize}
    \item We show that expressing 3D motion as question-aligned relative trajectories makes motion evidence easier for MLLMs to \textit{digest}, leading to more effective 4D QA learning than world-coordinate representations.
    \item We propose {\ours}, a pipeline combining \groundingmodule that identifies the perspective required by the question in the video with \trajectoryqa that reasons jointly over the resulting relative trajectories and visual evidence for 4D QA.
    \item Experiments on DSI-Bench and VLM4D demonstrate improved 4D reasoning across multiple MLLM backbones, with analyses supporting the importance of question alignment and learned trajectory use.
\end{itemize}

\section{Related Work}

\subsection{Dynamic Spatial Understanding in MLLMs}

Spatial understanding in MLLMs has expanded from learning spatial relations in individual images~\cite{SpatialVLM} to reasoning about environments observed across multiple views~\cite{VSI-Bench, MindCube}.
Extending this ability to dynamic scenes requires distinguishing object motion from camera motion and reasoning about changes in 3D space over time.
DSI-Bench~\cite{DSI-Bench}, VLM4D~\cite{VLM4D}, and Dyn-Bench~\cite{Dyn-Bench} evaluate these abilities and reveal persistent difficulties in interpreting motion and evolving spatial relations.
Recent work addresses these difficulties through training data that supervises dynamic spatial understanding~\cite{DSR-Suite, 4DP-QA, MLLM-4D} and learning strategies that encourage reasoning about how scenes change over time~\cite{MLLM-4D, 4DThinker}.
Building on efforts to improve dynamic spatial understanding in MLLMs, we show that expressing 3D trajectories from the perspective required by the question enables more effective use of motion evidence for 4D QA.

\subsection{Geometry-aware Spatial Reasoning}

For 3D spatial reasoning, geometry-aware MLLMs integrate geometric features~\cite{VG-LLM,Spatial-MLLM,VLM-3R,GeoThinker,SpatialStack}, use metric maps~\cite{Map2Thought}, or perform computations in reference coordinate systems~\cite{GCA}.
APC~\cite{APC} and LeRF~\cite{LeRF} address the question's perspective in static scenes through viewpoint transformations and explicit reference coordinate systems, respectively.
For 4D reasoning, GSM~\cite{DSR-Suite} selects question-relevant geometric features, while DynThinker~\cite{DynThinker} integrates spatial and temporal features.
GeoSR~\cite{GeoSR} promotes geometric evidence use through visual masking and gated fusion in both 3D and 4D reasoning.

Explicit trajectories also support reasoning and supervision.
As reasoning inputs, MASS~\cite{MASS} represents 3D motion as text for physics reasoning with reinforcement fine-tuning.
DynTrace~\cite{DynTrace} combines trajectory visualizations with graphs of object dynamics and relations for training-free inference.
For supervision, DSR-Suite~\cite{DSR-Suite} generates QA pairs using trajectories expressed relative to observers, while 4DP-QA~\cite{4DP-QA} trains MLLMs to predict world trajectories projected through a fixed reference camera.

While prior trajectory-based approaches primarily use the question to select what to track, we examine how expressing trajectories in question-aligned coordinate system affects QA learning.
We show that relative trajectories provide more effective motion evidence than world trajectories.

\begin{figure}[!t]
    \centering
    \includegraphics[width=\columnwidth]{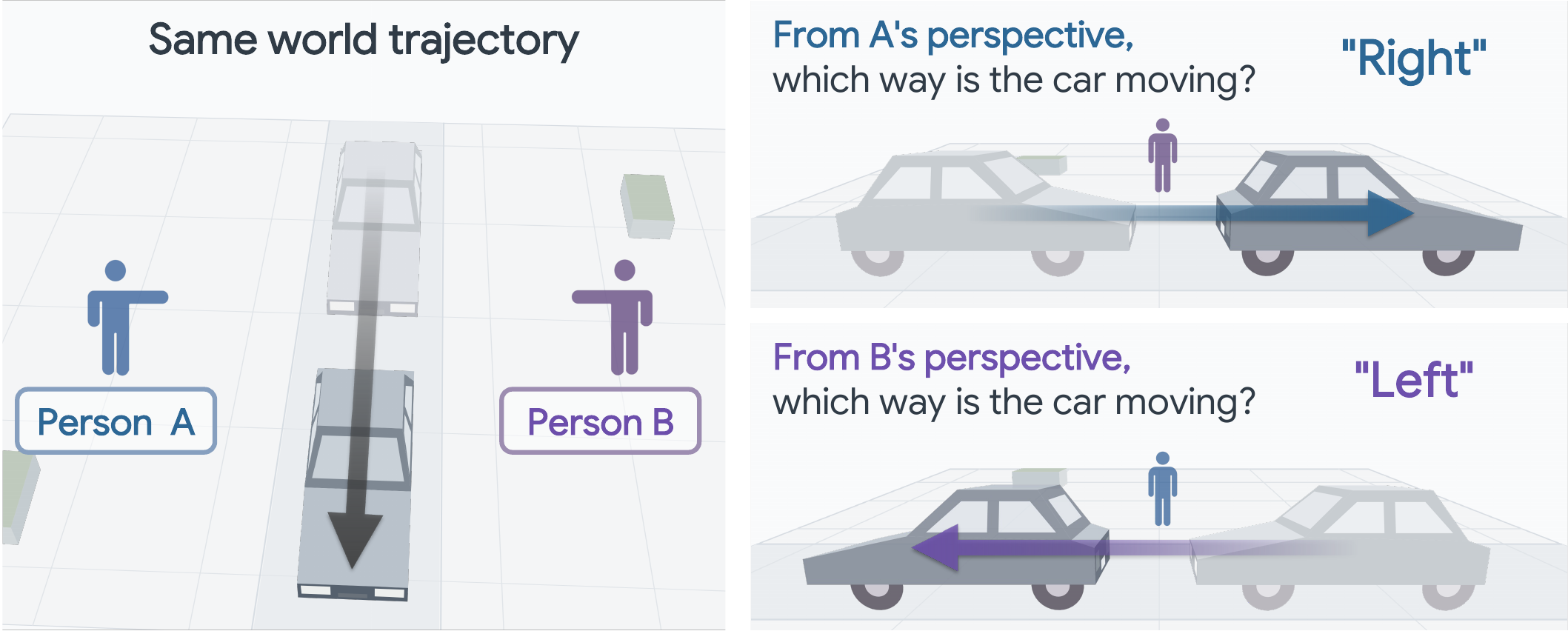}
    \caption{\textbf{Same motion, different perspectives.}
    }
    \vspace{-10pt}
    \label{fig:motivation_example}
\end{figure}

\section{Motivation}
\label{sec:motivation}

A target's 3D trajectory describes its movement, but interpreting that movement requires a \textit{perspective}: the reference position and orientation from which the target is viewed.
In Fig.~\ref{fig:motivation_example}, the same car motion is rightward from person A's perspective and leftward from person B's.
The world trajectory remains unchanged, yet answering each question requires interpreting it from the specified observer's viewpoint.
In this section, we therefore ask, \textit{Do relative trajectories expressed from the perspective required by each question improve MLLMs' 4D Understanding?}

\subsection{Compared Baselines}

To examine how perspective affects learning from trajectory evidence, we compare a QA baseline trained with supervised fine-tuning (SFT) against three trajectory variants.
We evaluate on BEDLAM2-Val, a QA set we construct from synthetic BEDLAM2 videos~\cite{BEDLAM2}, whose ground-truth trajectories and human orientations enable controlled comparisons of trajectory representations.
The QA validation set covers relative position, distance, object and camera movement, and speed.
All variants receive the same video and question, and the trajectory variants described below share the same ground-truth target and geometry.
Additional implementation details are provided in Appendix~\ref{sec:suppl_motivation_setup}.

\textbf{World Trajectory} provides explicit 3D motion evidence using the world-coordinate origin and axes fixed to the initial camera orientation.
\textbf{World + origin + $\mathbf{R}$} additionally provides the reference positions and orientations required by the question as separate inputs, while keeping the trajectory in world coordinates.
\textbf{Relative Trajectory} instead directly expresses the target's trajectory in the reference coordinate system required by the question.
Comparing the latter two variants allows us to investigate whether explicitly incorporating that perspective into the trajectory representation benefits QA learning beyond providing the reference information alongside world trajectories.

\begin{figure}[!t]
    \centering
    \includegraphics[width=\columnwidth]{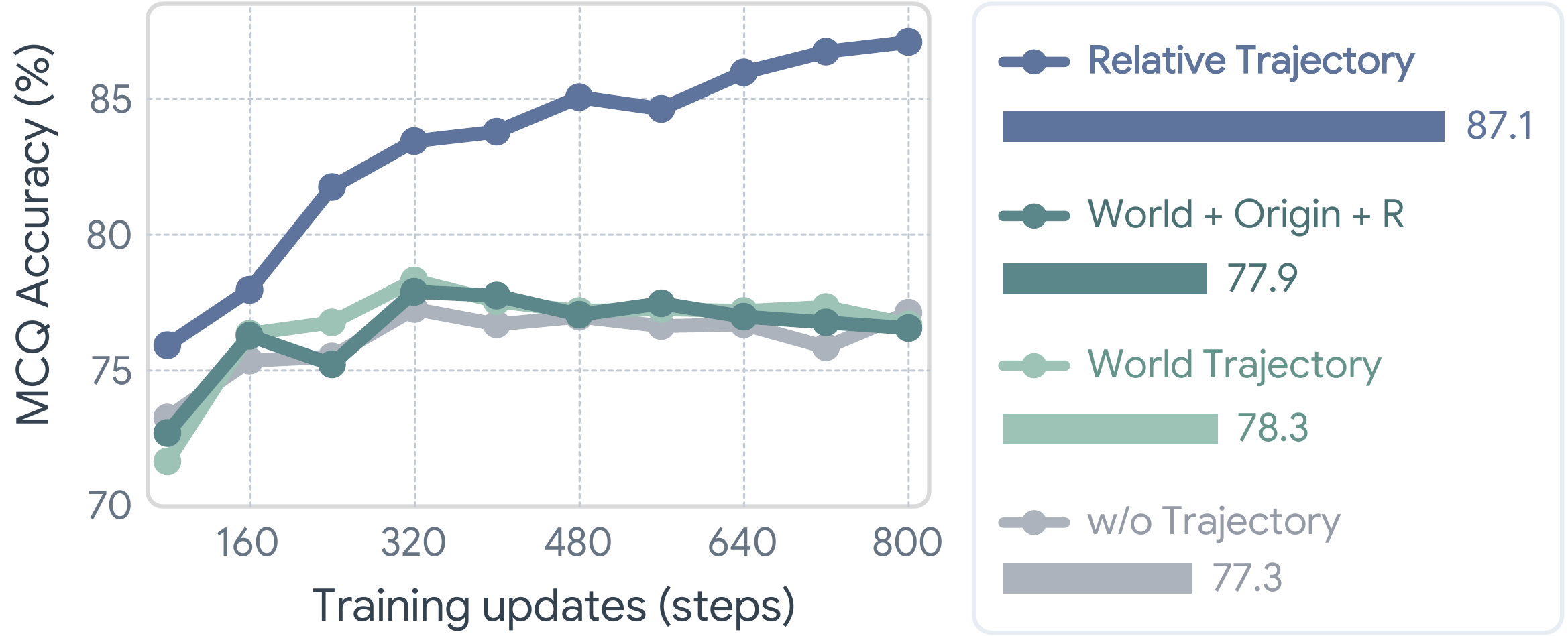}
    \vspace{-14pt}
    \caption{\textbf{Effect of relative trajectory on 4D QA.}
    }
    \vspace{-10pt}
    \label{fig:motivation}
\end{figure}

\begin{figure*}[!t]
    \centering
    \includegraphics[width=\textwidth]{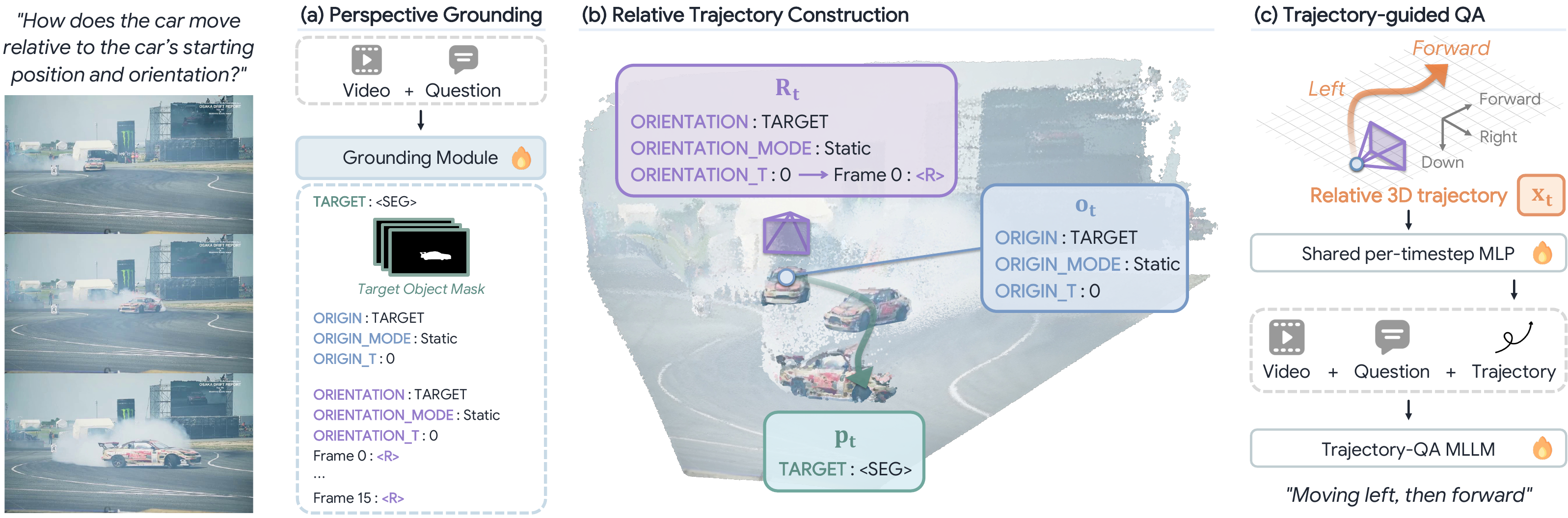}
    \caption{\textbf{Overall pipeline.}
    (a) The \groundingmodule identifies the target and question-aligned reference position and orientation, predicting structured fields, object masks, and reference rotations. (b) The recovered 3D trajectory is expressed relative to the required origin and axes. (c) A shared MLP embeds per-timestep trajectory features as tokens, which the \trajectoryqa combines with the video and question to predict the answer.
    }
    \label{fig:method}
    \vspace{-10pt}
\end{figure*}

\subsection{How Should MLLMs See a 3D Trajectory?}

Fig.~\ref{fig:motivation} shows that world trajectories yield only a modest improvement over the SFT baseline (w/o Trajectory), even when augmented with the corresponding origins and orientations.
Under the same training setup, relative trajectories achieve 87.1, outperforming World + origin + $R$ by 9.2.

These results suggest that expressing motion from the question's perspective helps the model learn to use trajectory information for QA.
In relative trajectory, positions and displacements describe motion with respect to the origin and directions aligned with the question.
The resulting representation aligns geometric evidence with the question's perspective, and improves the performance over world trajectories appended with the same reference information.

These findings motivate us to use the question to determine \textit{whose motion to represent} and \textit{from which perspective}.
Our method grounds the target, origin, orientation from the video and question, then uses these predictions to construct a relative trajectory for QA.

\section{Method}

\subsection{Overview}
\label{sec:method_overview}

Given a video and a question, we express a question-aligned relative trajectory $\{\mathbf x_t\}_{t=0}^{T-1}$ and use it as 3D motion evidence for predicting an answer $a$.
Here, $T$ is the number of sampled video frames, and $\mathbf x_t\in\mathbb R^3$ expresses the target's position at timestep $t$ in the question-aligned coordinate system.
Motivated by our controlled study, we incorporate the question's reference position and orientation directly into the trajectory, so that the QA model learns from motion already expressed from the required perspective.

As shown in Fig.~\ref{fig:method}, \ours consists of three steps.
First, the \groundingmodule identifies whose motion to represent, along with the reference position and orientation required by the question, including whether each reference changes over time or remains fixed.
The module provides object masks and reference rotations to locate the selected entities and recover the reference axes.
Second, we recover 3D trajectory of grounded target using an external geometry model~\cite{D4RT}, then express the trajectory in the coordinate system specified by the grounded references.
Finally, the \trajectoryqa learns to use tokens encoded from the relative trajectory alongside the video and question to generate the answer.
Additional methodological details are provided in Appendix~\ref{sec:suppl_additional_implementation}.

\subsection{Question-aligned Perspective Grounding}
\label{sec:perspective_grounding}

Constructing a question-aligned relative trajectory requires grounding both the \textit{target} and the \textit{perspective}.
The target is represented by segmentation, identifying the object region whose 3D motion the trajectory represents.
The perspective determines from where and which axes the target's motion is expressed: an \textit{origin} specifies the reference position, while \textit{orientation} of the reference axes is represented by a rotation matrix.

Prior works have addressed individual capabilities needed for the relative trajectory construction, including object segmentation~\cite{Sa2VA, DecAF} and perspective grounding for static scenes~\cite{APC, LeRF}.
However, as explored in Sec.~\ref{sec:motivation}, constructing question-aligned relative trajectories requires the joint use of all these grounding capabilities.
We therefore design a single \groundingmodule that combines structured output generation with mask and rotation decoders to handle diverse targets and perspectives in dynamic scenes.

\begin{table}[!t]
    \centering
    \small
    \setlength{\tabcolsep}{8pt}
    \renewcommand{\arraystretch}{1.18}
    \arrayrulecolor{black}
    
    \def\featureicon#1{%
        \raisebox{-0.15em}{%
            \IfFileExists{#1}{%
                \includegraphics[
                    draft=false,
                    width=1.1em,
                    height=1.1em,
                    keepaspectratio
                ]{#1}%
            }{%
                \phantom{\rule{1.1em}{1.1em}}%
            }%
        }\hspace{0.3em}%
    }
    \caption{%
        \textbf{Structured output schema of the \groundingmodule.}
    }
    \vspace{-5pt}
    \resizebox{\columnwidth}{!}{%
        \begin{tabular}{lll}
            \hline
            \noalign{\vskip 3pt}

            \textbf{Component}
            & \cellcolor{trajheader}\textbf{Output field}
            & \cellcolor{trajheader}\textbf{Allowed values} \\
            \noalign{\vskip 3pt}

            \featureicon{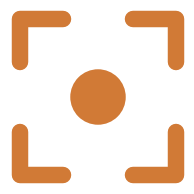}Target
            & \cellcolor{trajcell}\texttt{\textbf{TARGET}}
            & \cellcolor{trajcell}$<$SEG$>$ / CAM \\
            \noalign{\vskip 3pt}

            \featureicon{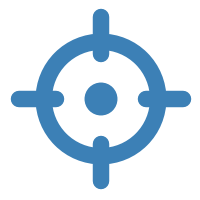}Origin
            & \cellcolor{trajcell}\texttt{\textbf{ORIGIN}}
            & \cellcolor{trajcell}TARGET / $<$SEG$>$ / CAM / WORLD \\
            \noalign{\vskip 1.5pt}

            & \cellcolor{trajcell}\texttt{\textbf{ORIGIN\_MODE}}
            & \cellcolor{trajcell}Dynamic / Static \\
            \noalign{\vskip 1.5pt}

            & \cellcolor{trajcell}\texttt{\textbf{ORIGIN\_T}}
            & \cellcolor{trajcell}$\{0, \ldots, T-1\}$ \\
            \noalign{\vskip 3pt}

            \featureicon{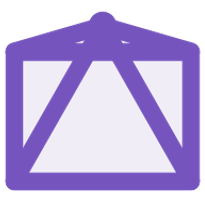}Orientation
            & \cellcolor{trajcell}\texttt{\textbf{ORIENTATION}}
            & \cellcolor{trajcell}TARGET / ORIGIN / CAM / WORLD \\
            \noalign{\vskip 1.5pt}

            & \cellcolor{trajcell}\texttt{\textbf{ORIENTATION\_MODE}}
            & \cellcolor{trajcell}Dynamic / Static \\
            \noalign{\vskip 1.5pt}

            & \cellcolor{trajcell}\texttt{\textbf{ORIENTATION\_T}}
            & \cellcolor{trajcell}$\{0, \ldots, T-1\}$ \\
            \noalign{\vskip 3pt}

            \hline
        \end{tabular}%
    }
    \vspace{-10pt}
    \label{tab:grounding_output}
\end{table}
\begin{figure*}[t]
    \centering
    \includegraphics[width=\textwidth]{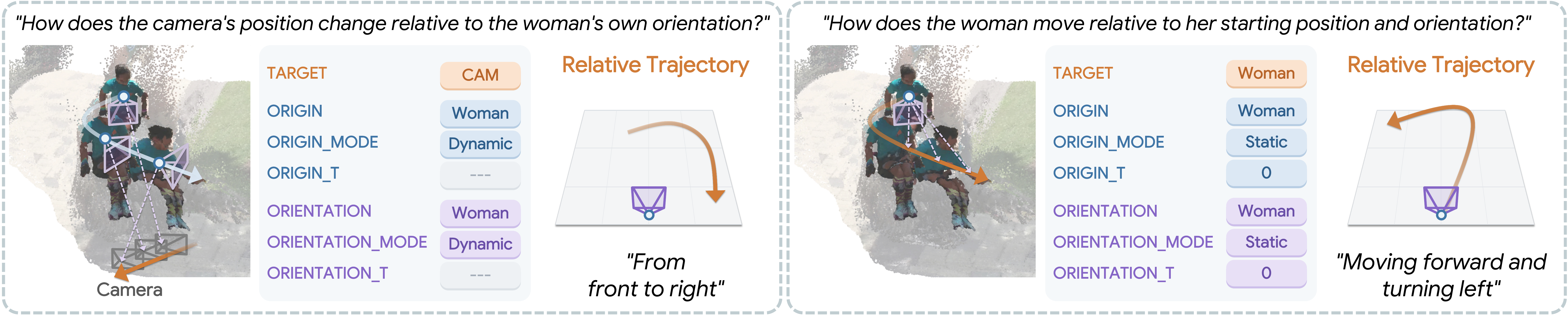}
    \vspace{-15pt}
    \caption{\textbf{Question-aligned grounding of targets and reference perspectives.}
    For the same video, different questions determine different targets and reference perspectives.
    The results guide the construction of question-aligned relative trajectories, providing distinct 3D motion evidence for each question.
    In this example, ``Woman'' is used for readability; in practice, the object is represented by \texttt{<SEG>}, which a mask decoder uses to predict a sequence of object masks.
    }
    \vspace{-10pt}
    \label{fig:relative_perspective}
\end{figure*}

\paragrapht{Structured output generation.}
To represent the diverse perspectives required by 4D questions, we encode these components in the structured fields of Tab.~\ref{tab:grounding_output}, which the \groundingmodule autoregressively generates from $T$ uniformly sampled video frames and the question.

Fig.~\ref{fig:relative_perspective} illustrates how the target and the perspective required by the question is expressed as structured output.
In the left example, the camera is the target, while the reference perspective follows the woman's evolving position and orientation.
In the right example, the woman is the target, while the reference perspective remains fixed at her starting position and orientation.

\paragrapht{Entity grounding.}
When the target or reference is an object that requires visual localization, the grounding module generates a \texttt{<SEG>} token.
The mask decoder uses this token to predict a mask sequence~\cite{LISA}, providing image regions for subsequent 3D trajectory extraction and reference orientation estimation.

\paragrapht{Reference orientation grounding.}
To interpret directions such as right and forward from the question's perspective, we recover the selected reference's 3D axes.
A rotation decoder predicts a rotation matrix at each timestep, whose columns represent these axes in the current camera coordinates.
For example, in Fig.~\ref{fig:relative_perspective} \textit{(left)}, the woman's changing orientation provides the reference axes for interpreting the camera's motion as moving from her front to her right.

\subsection{Relative Trajectory Representation}
\label{sec:relative_trajectory}

We incorporate the grounded perspective into the trajectory itself, so that the target's motion can be interpreted directly in the reference coordinate required by the question.
Specifically, we first recover the target and reference positions in 3D, then express the target's trajectory relative to the reference position and axes identified by the \groundingmodule.
The resulting relative trajectory is used to construct per-timestep features for QA.

\paragrapht{3D trajectory extraction.}
We use the grounded masks to recover a 3D trajectory for each selected object, providing the target and reference positions needed for coordinate transformation.
We extract these trajectories from 3D point tracks estimated by an external video geometry model~\cite{D4RT}, using object masks to select points within the object regions.
All positions are expressed in a world coordinate system anchored to the first frame's camera pose.
We denote the target's position in the world coordinate by $\mathbf p_t$.

\paragrapht{Relative coordinate transformation.}
We now convert the world trajectory into a relative trajectory expressed in question-aligned coordinate system.
To do so, we subtract the reference origin from the target's position and express the resulting displacement along the selected axes.
We first transform the predicted reference axes from camera coordinates into world coordinates.
Let $\mathbf o_t\in\mathbb R^3$ and $\mathbf C_t\in\mathrm{SO}(3)$ denote the reference origin and the rotation matrix whose columns define the reference axes, respectively.

With the origin and axes defined, the target's relative position is
\begin{equation}
    \mathbf x_t = \mathbf C_t^\top(\mathbf p_t-\mathbf o_t)\in\mathbb R^3.
    \label{eq:relative_trajectory}
\end{equation}
The resulting sequence $\{\mathbf x_t\}_{t=0}^{T-1}$ forms the \textit{relative trajectory}, expressing the target's positions from the perspective required by the question.

\subsection{Trajectory-guided Question Answering}
\label{sec:trajectory_qa}

\begin{table}[!t]
    \centering
    \small
    \setlength{\tabcolsep}{5pt}
    \renewcommand{\arraystretch}{1.18}
    \arrayrulecolor{black}

    \def\featureicon#1{%
        \raisebox{-0.15em}{%
            \IfFileExists{#1}{%
                \includegraphics[
                    draft=false,
                    width=1.1em,
                    height=1.1em,
                    keepaspectratio
                ]{#1}%
            }{%
                \phantom{\rule{1.1em}{1.1em}}%
            }%
        }\hspace{0.3em}%
    }
    \caption{
        \textbf{Per-timestep 16-dimensional trajectory features.}
    }
    \vspace{-5pt}
    \resizebox{\columnwidth}{!}{%
    \begin{tabular}{llc}
        \hline
        \noalign{\vskip 3pt}

        \textbf{Feature}
        & \cellcolor{trajheader}\textbf{Description}
        & \cellcolor{trajheader}\textbf{Dim.} \\
        \noalign{\vskip 3pt}

        \featureicon{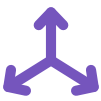} XYZ
        & \cellcolor{trajcell} Relative position ($\mathbf{x}_t$)
        & \cellcolor{trajcell} 3 \\
        \noalign{\vskip 3pt}

        \multirow{2}{*}{\featureicon{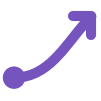} Motion}
        & \cellcolor{trajcell} Adjacent-step difference ($\mathbf{x}_t-\mathbf{x}_{t-1}$)
        & \cellcolor{trajcell} 3 \\
        \noalign{\vskip 1.5pt}

        & \cellcolor{trajcell} Displacement from first valid position ($\mathbf{x}_t-\mathbf{x}_{t_0}$)
        & \cellcolor{trajcell} 3 \\
        \noalign{\vskip 3pt}

        \featureicon{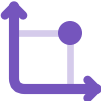} UV
        & \cellcolor{trajcell} Target image-plane location
        & \cellcolor{trajcell} 2 \\
        \noalign{\vskip 3pt}

        \featureicon{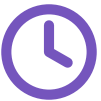} Time
        & \cellcolor{trajcell} Normalized time and time difference
        & \cellcolor{trajcell} 2 \\
        \noalign{\vskip 3pt}

        \featureicon{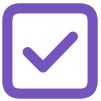} Validity
        & \cellcolor{trajcell} Position/step validity and valid fraction
        & \cellcolor{trajcell} 3 \\
        \noalign{\vskip 3pt}

        \hline
    \end{tabular}%
    }
    \vspace{-10pt}
    \label{tab:trajectory_features}
\end{table}

\trajectoryqa learns to interpret and use the relative trajectory for 4D QA alongside the scene and visual context provided by video.
We represent the trajectory with per-timestep features, then embed these features as tokens for joint processing with the video and question.

\paragrapht{Trajectory features.}
To provide both position and motion information under the grounded perspective, we construct per-timestep features $\mathbf f_t\in\mathbb R^{16}$ from the relative trajectory, as summarized in Tab.~\ref{tab:trajectory_features}.
We compute displacement features \textit{after} coordinate transformation to retain the effects of the selected origin and axes.
Relative positions and displacement features share a single normalization scale across the video, preserving relative changes in distance and speed.

\paragrapht{Trajectory tokens.}
To let the QA model jointly process trajectory evidence and visual context, we map the trajectory features into its token embedding space.
A shared MLP $\phi:\mathbb R^{16}\rightarrow\mathbb R^d$ converts each feature vector into a trajectory token,
\begin{equation}
    \mathbf z_t=v_t\,\phi(\mathbf f_t)\in\mathbb R^d,
    \label{eq:trajectory_token}
\end{equation}
where $d$ is the QA model's token embedding dimension and $v_t\in\{0,1\}$ indicates whether the relative position is valid.
\trajectoryqa jointly processes trajectory tokens over the $T$ video frames and the question to generate the answer autoregressively.

\subsection{Training Objectives}
\label{sec:training_objectives}

\paragraph{Grounding objective.}
We jointly supervise the structured fields, masks, and reference rotations to obtain the grounding information required for relative trajectory construction:
\begin{equation}
    \mathcal L_{\mathrm{ground}}=
    \mathcal L_{\mathrm{role}}
    +\mathcal L_{\mathrm{mask}}
    +\mathcal L_{\mathrm{rot}}
    +\lambda\mathcal L_{\mathrm{temp}}.
    \label{eq:grounding_loss}
\end{equation}
Here, $\mathcal L_{\mathrm{role}}$ is token cross-entropy over the structured fields.
The segmentation loss $\mathcal L_{\mathrm{mask}}$ combines binary cross-entropy and Dice loss.
The rotation loss $\mathcal L_{\mathrm{rot}}$ measures the element-wise squared error between predicted and ground-truth rotation matrices.
The temporal loss $\mathcal L_{\mathrm{temp}}$ applies the same error to relative rotations between adjacent frames to supervise orientation changes, with $\lambda=0.25$.

\paragrapht{QA objective.}
We train the \trajectoryqa to use relative trajectories as motion evidence by supervising answer generation conditioned on the video, trajectory, and question.
Let $\mathbf X$ denote the combined input embeddings for the video, trajectory, question, and answer options.
For a ground-truth answer $a=(a_1,\ldots,a_L)$ of $L$ tokens, we minimize
\begin{equation}
    \mathcal L_{\mathrm{QA}}=
    -\sum_{i=1}^{L}\log p_\theta(a_i\mid\mathbf X,a_{<i}).
    \label{eq:trajectory_qa_loss}
\end{equation}
Here, $a_{<i}=(a_1,\ldots,a_{i-1})$ denotes the preceding answer tokens, and $p_\theta$ is the QA model's next-token distribution with trainable parameters $\theta$.

\section{Experiments}

In this section, we describe the dataset and benchmarks (Sec.~\ref{sec:benchmark}), followed by implementation details (Sec.~\ref{sec:train_inference_setup}).
We then present quantitative (Sec.~\ref{sec:quan}) and qualitative results (Sec.~\ref{sec:qual}) and analyze how the choice of reference coordinate, grounding and trajectory accuracy, and trajectory input format affect 4D QA (Sec.~\ref{sec:analysis}).
Additional analyses of \ours are provided in Appendix~\ref{sec:suppl_experiments}.

\subsection{Training Datasets and Benchmarks}
\label{sec:benchmark}

\paragraph{Training dataset.}
We construct \ourdataset from short clips of BEDLAM2~\cite{BEDLAM2} and Koala-36M~\cite{Koala-36M}, with 35,169 questions: 16,881 synthetic (48.0\%) and 18,288 real (52.0\%).
The questions span eight types covering relative position, relative position change, distance change, object movement, camera movement, rotation, speed change, and combined.
Dataset statistics and annotation details are provided in Appendix~\ref{sec:suppl_annotation_pipeline}.

\paragrapht{Evaluation benchmarks.}
We evaluate \ours on DSI-Bench~\cite{DSI-Bench} and VLM4D~\cite{VLM4D}, external benchmarks for 3D motion and evolving spatial relationships, using multiple-choice QA accuracy.
For DSI-Bench, we report Object--Scene, Observer--Scene, and Observer--Object results, along with overall sample-wise (DSI-S) and group-wise (DSI-G) accuracy.
DSI-G counts a group as correct when at least three of its four spatio-temporal flip variants are answered correctly.
For VLM4D, we report accuracy on the real and synthetic subsets and overall.

\begin{figure}[!t]
    \centering
    \includegraphics[width=0.8\columnwidth]{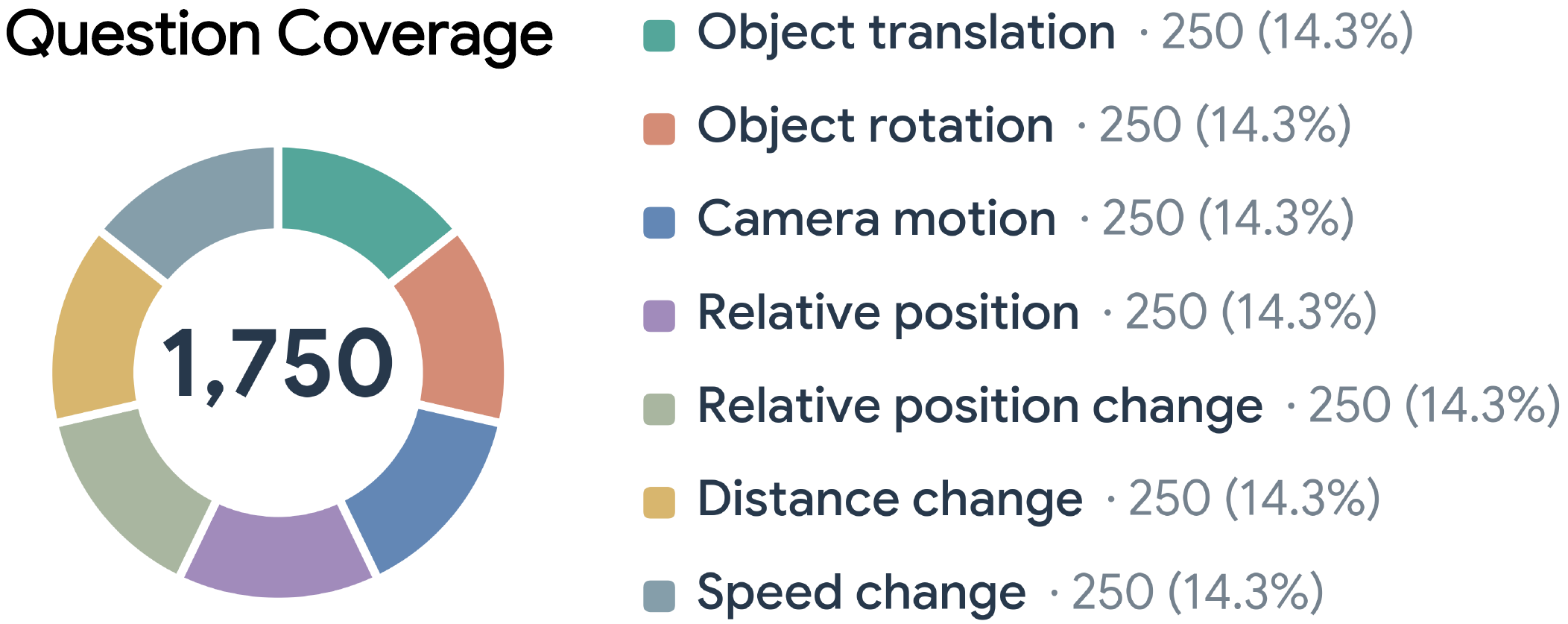}
    \caption{
    \textbf{Overall statistics in \ourval.}
    The validation set contains 1,750 questions with 7 categories, 250 samples per category.
    }
    \vspace{-10pt}
    \label{fig:val_statistics}
\end{figure}

\paragrapht{Validation set.}
We use \ourval to examine whether relative trajectories support reasoning about diverse physical properties.
This held-out split of \ourdataset includes synthetic and real videos, with 1,750 questions balanced across seven categories (Fig.~\ref{fig:val_statistics}).
The validation set covers object and camera motion, relative position, distance, and speed under diverse target and reference conditions.
Its source clips are distinct from training clips.

\begin{table*}[t]
    \centering
    \small
    \setlength{\tabcolsep}{6pt}
    \caption{\textbf{Comparison on DSI-Bench and VLM4D.}
    \textbf{Bold} and \underline{underline} denote the best and second-best scores among non-proprietary models.
    Models marked with $\dagger$ report results trained on our dataset.
    }
    \vspace{-5pt}
    \resizebox{\textwidth}{!}{%
    \begin{tabular}{l|cccccc|c|c|ccc}
        \toprule
        \multirow{4}{*}{Model}
        & \multicolumn{7}{c|}{DSI-S}
        & \multicolumn{1}{c|}{DSI-G}
        & \multicolumn{3}{c}{VLM4D} \\
        \cmidrule(lr){2-8} \cmidrule(lr){9-9} \cmidrule(lr){10-12}
        & \multicolumn{2}{c}{Object--Scene}
        & \multicolumn{2}{c}{Observer--Scene}
        & \multicolumn{2}{c|}{Observer--Object}
        & \multirow{2.4}{*}{Overall}
        & \multirow{2.4}{*}{Overall}
        & \multirow{2.4}{*}{Real}
        & \multirow{2.4}{*}{Synthetic}
        & \multirow{2.4}{*}{Overall} \\
        \cmidrule(lr){2-3} \cmidrule(lr){4-5} \cmidrule(lr){6-7}
        & Fixed-Obs. & Dyn-Obs.
        & Static-Sce. & Dyn-Sce. & Distance & Orientation & & & & & \\
        \midrule
        \multicolumn{12}{l}{\textit{Proprietary Models}} \\
        \midrule
        Gemini-2.5-Pro~\cite{Gemini2.5-Pro} & --- & --- & --- & --- & --- & --- & 46.9 & 27.1 & --- & --- & 62.0 \\
        GPT-5~\cite{GPT-5} & --- & --- & --- & --- & --- & --- & 40.1 & 21.9 & --- & --- & 67.2 \\
        GPT-5.6-Sol~\cite{GPT-5.6-Sol} & --- & --- & --- & --- & --- & --- & 58.8 & 42.2 & --- & --- & 79.3 \\
        \midrule
        \multicolumn{12}{l}{\textit{Open-source General Models}} \\
        \midrule
        Qwen3-VL-8B~\cite{Qwen3} & 45.0 & 45.4 & 38.4 & 37.1 & 64.5 & 36.5 & 42.9 & 22.0 & 56.2 & 55.5 & 56.0 \\
        Qwen3.5-2B~\cite{Qwen3.5} & 36.4 & 38.3 & 30.3 & 34.7 & 44.6 & 30.3 & 36.0 & 13.4 & 46.9 & 41.6 & 45.6 \\
        Qwen3.5-4B~\cite{Qwen3.5} & 36.8 & 42.4 & 31.3 & 32.3 & 60.9 & 38.5 & 38.5 & 14.2 & 59.3 & 50.6 & 57.2 \\
        Qwen3.5-9B~\cite{Qwen3.5} & 39.3 & 44.0 & 38.5 & 39.9 & 67.9 & 43.5 & 43.4 & 22.0 & 59.1 & 62.9 & 60.0 \\
        \midrule
        \multicolumn{12}{l}{\textit{4D-specialized Models}} \\
        \midrule
        4DThinker-4DRL~\cite{4DThinker} (Qwen2.5-VL-3B) & 31.5 & 37.2 & 25.9 & 33.3 & 19.9 & 31.2 & 32.3 & 17.0 & 44.0 & 28.8 & 40.3 \\
        MLLM-4D~\cite{MLLM-4D} (Qwen3-VL-8B) & 41.2 & 42.1 & 36.7 & 36.8 & 74.1 & 32.4 & 41.7 & 23.0 & 59.9 & 54.2 & 58.5 \\
        GSM~\cite{DSR-Suite} (Qwen2.5-VL-7B) & 45.3 & 42.8 & 34.5 & 33.0 & 63.6 & 31.5 & 40.0 & 11.6 & 49.5 & 48.5 & 49.3 \\
        \rowcolor{lightgray!15}
        GSM$^\dagger$~\cite{DSR-Suite} (Qwen3.5-4B) & 48.4 & 45.3 & 36.4 & 35.5 & 86.8 & 50.6 & 44.9 & 22.7 & 60.9 & 63.1 & 61.4 \\
        \rowcolor{lightgray!15}
        GSM$^\dagger$~\cite{DSR-Suite} (Qwen3.5-9B) & 50.4 & 46.8 & 51.0 & 40.1 & \textbf{88.0} & 50.9 & 49.0 & 27.1 & 63.0 & 64.9 & 63.5 \\
        GeoSR-4D~\cite{GeoSR} (Qwen2.5-VL-7B) & 44.5 & 46.0 & 37.2 & 35.5 & 56.9 & 25.3 & 41.3 & 14.3 & 43.8 & 41.1 & 43.1 \\
        \rowcolor{lightgray!15}
        GeoSR-4D$^\dagger$~\cite{GeoSR} (Qwen3.5-4B) & 45.1 & 42.2 & 29.2 & 31.4 & 71.7 & 46.2 & 40.0 & 15.7 & 53.4 & 52.6 & 53.2 \\
        \rowcolor{lightgray!15}
        GeoSR-4D$^\dagger$~\cite{GeoSR} (Qwen3.5-9B) & 46.4 & 42.8 & 34.1 & 35.3 & 81.5 & 51.5 & 43.2 & 18.2 & 58.6 & 62.2 & 59.5 \\
        \midrule
        \rowcolor{blue}
        \textbf{\ours} (Qwen3-VL-8B) & 53.6 & 51.6 & \underline{57.8} & \underline{63.6} & 80.6 & 49.1 & 58.5 & 42.6 & 58.4 & 64.5 & 59.9 \\
        \rowcolor{blue}
        \textbf{\ours} (Qwen3.5-2B) & 50.7 & 49.3 & 52.0 & 58.8 & 75.5 & 50.9 & 54.9 & 41.0 & 51.1 & 53.3 & 51.6 \\
        \rowcolor{blue}
        \textbf{\ours} (Qwen3.5-4B) & \underline{55.5} & \underline{55.4} & 53.3 & 62.2 & \underline{87.0} & \textbf{53.2} & \underline{59.6} & \underline{46.9} & \underline{63.5} & \underline{65.8} & \underline{64.0} \\
        \rowcolor{blue}
        \textbf{\ours} (Qwen3.5-9B) & \textbf{58.8} & \textbf{56.5} & \textbf{62.5} & \textbf{67.8} & \textbf{88.0} & \underline{52.4} & \textbf{63.3} & \textbf{51.9} & \textbf{65.6} & \textbf{66.7} & \textbf{65.9} \\
        \bottomrule
    \end{tabular}%
    }
    \label{tab:main_quan}
\end{table*}

\subsection{Implementation Details}
\label{sec:train_inference_setup}

Following prior works~\cite{4DThinker, MLLM-4D, DSR-Suite, GeoSR}, we use Qwen3.5-{2B, 4B, 9B}~\cite{Qwen3.5} and Qwen3-VL-8B-Instruct~\cite{Qwen3} as QA backbones.
All configurations use Qwen3.5-2B for grounding with 16 uniformly sampled frames.
\trajectoryqa receives 16 trajectory tokens along with the video and question.
Both modules fine-tune the language model and multimodal projector via LoRA~\cite{LoRA}, keeping the vision backbone frozen; QA training also optimizes the trajectory MLP.
The QA module and all baselines use 32 uniformly sampled frames for consistent comparisons.
Additional implementation details are provided in Appendices~\ref{sec:suppl_training_strategy} and ~\ref{sec:suppl_optim}.

\begin{table*}[t]
    \centering
    \small
    \setlength{\tabcolsep}{10pt}
    \caption{
    \textbf{Comparison on \ourval.}
    Fine-tuned methods share the same training data and backbone within each group.
    \textbf{Bold} and \underline{underline} denote the best and second-best scores within each backbone group.
    }
    \resizebox{\textwidth}{!}{%
    \begin{tabular}{l|l|ccccccc|c}
        \toprule
        \multirow{2}{*}{Models}
        & \multirow{2}{*}{Method}
        & Object
        & Object
        & Camera Translation
        & Relative
        & Relative
        & Distance
        & Speed
        & \multirow{2}{*}{Overall} \\
        & & Translation
        & Rotation
        & \& Rotation
        & Position
        & Position Change
        & Change
        & Change
        & \\
        \midrule
        & Zero-shot
        & 43.2 & 35.6 & 44.8 & 41.6 & 31.2 & 48.0 & 60.4 & 43.5 \\
        & SFT Baseline
        & 53.6 & 45.2 & 54.4 & 51.6 & 40.8 & 57.6 & 79.6 & 54.7 \\
        \rowcolor{lightgray!15}
        \cellcolor{white}\multirow{-5}{*}{}
        & GSM~\cite{DSR-Suite}
        & \underline{56.8} & \underline{50.0}
        & \underline{58.0} & \underline{56.4}
        & \underline{46.8} & \underline{62.0}
        & \underline{81.6} & \underline{58.8} \\
        \rowcolor{lightgray!15}
        \cellcolor{white}\multirow{-5}{*}{}
        & GeoSR-4D~\cite{GeoSR}
        & 51.2 & 46.0 & 52.0 & 49.6 & 42.4 & 56.8 & 78.0 & 53.7 \\
        \rowcolor{blue}
        \cellcolor{white}\multirow{-5}{*}{Qwen3.5-4B}
        & \textbf{\ours}
        & \textbf{65.2} & \textbf{52.8}
        & \textbf{64.4} & \textbf{62.8}
        & \textbf{53.6} & \textbf{66.4}
        & \textbf{86.4} & \textbf{64.5} \\
        \midrule
        & Zero-shot
        & 48.4 & 44.4 & 50.4 & 50.4 & 37.6 & 57.6 & 64.0 & 50.4 \\
        & SFT Baseline
        & 60.8 & 52.0 & 60.4 & 57.6 & 50.0 & 65.6 & 79.6 & 60.9 \\
        \rowcolor{lightgray!15}
        \cellcolor{white}\multirow{-5}{*}{}
        & GSM~\cite{DSR-Suite}
        & \underline{64.0} & \underline{54.8}
        & \underline{63.2} & \underline{62.8}
        & \underline{52.4} & \underline{69.6}
        & \underline{82.0} & \underline{64.1} \\
        \rowcolor{lightgray!15}
        \cellcolor{white}\multirow{-5}{*}{}
        & GeoSR-4D~\cite{GeoSR}
        & 57.6 & 49.6 & 58.0 & 55.2 & 48.0 & 65.2 & 79.6 & 59.0 \\
        \rowcolor{blue}
        \cellcolor{white}\multirow{-5}{*}{Qwen3.5-9B}
        & \textbf{\ours}
        & \textbf{69.6} & \textbf{58.0}
        & \textbf{68.8} & \textbf{66.0}
        & \textbf{56.0} & \textbf{74.8}
        & \textbf{86.8} & \textbf{68.6} \\
        \bottomrule
    \end{tabular}%
    }
    \label{tab:val_quan}
\end{table*}

\subsection{Quantitative Results}
\label{sec:quan}

\paragraph{Results on DSI-Bench and VLM4D.}
Tab.~\ref{tab:main_quan} shows that \ours outperforms 4D-specialized models on both benchmarks, including GSM~\cite{DSR-Suite} and GeoSR-4D~\cite{GeoSR} under matched training data and backbones ($\dagger$).
With Qwen3.5-9B, \ours achieves the best overall scores among non-proprietary models on VLM4D, DSI-S, and DSI-G.

On DSI-Bench, gains across Object--Scene, Observer--Scene, and Observer--Object tasks support the effectiveness of relative trajectories in expressing 3D motion directly from the required perspective.
Both the Qwen3.5-4B and 9B variants of \ours surpass the reported GPT-5.6-Sol~\cite{GPT-5.6-Sol} results on DSI-S and DSI-G.

On VLM4D, \ours is competitive with proprietary models at 4B and further improves at 9B.
These results demonstrate that the benefits of question-aligned relative trajectories extend to broader 4D understanding.

\paragrapht{Results on \ourval.}
Under matched training data and backbones, \ours outperforms the SFT, GSM, and GeoSR-4D baselines across all seven categories with both backbones (Tab.~\ref{tab:val_quan}).
These gains support question-aligned trajectory evidence for interpreting motion and evolving spatial configurations.

\begin{figure}[!ht]
    \centering
    \includegraphics[width=\columnwidth]{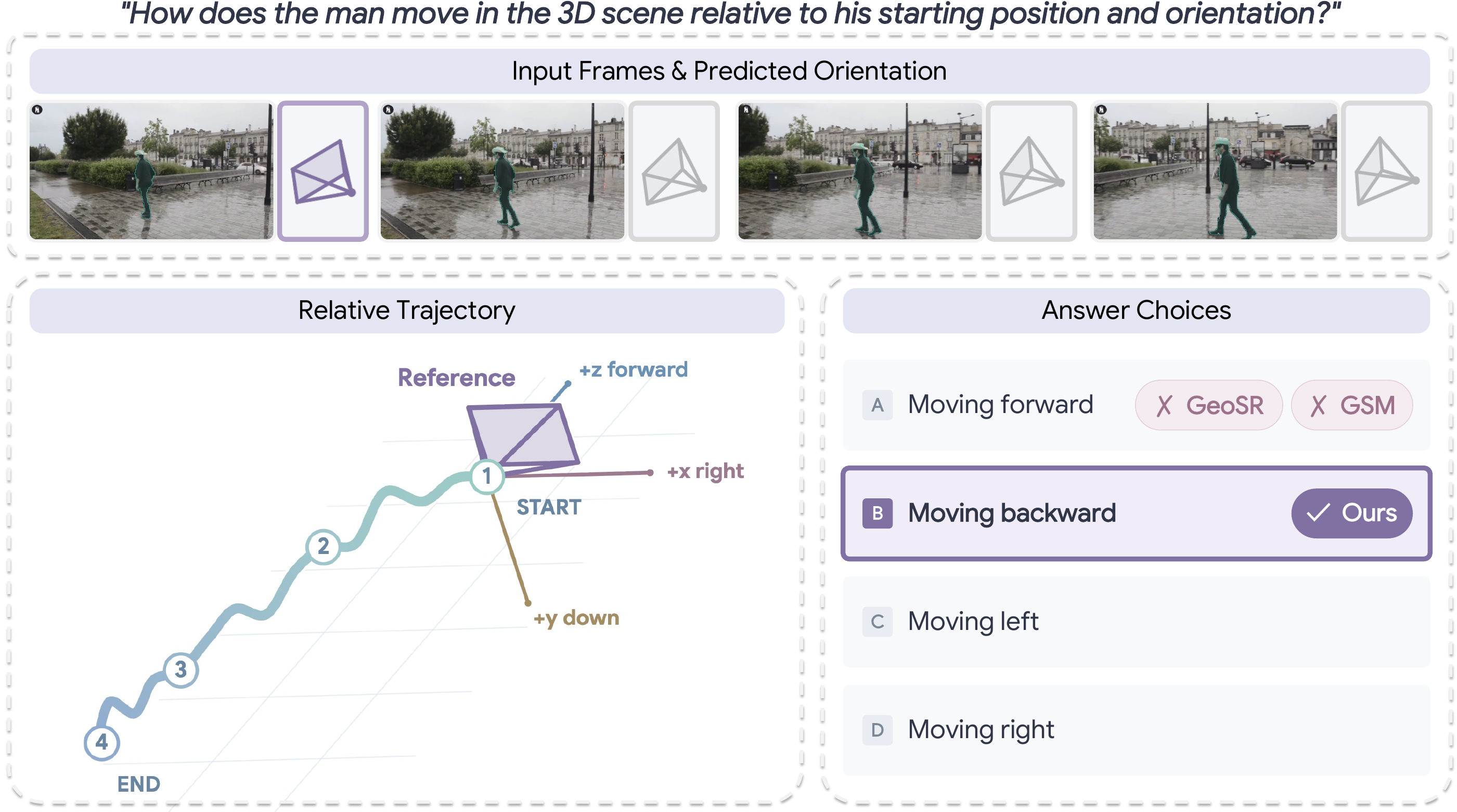}
    \vspace{-15pt}
    \caption{\textbf{Qualitative results.}
    Using question-aligned relative trajectories, \ours correctly identifies the man's backward movement, while the baselines confuse motion directions.
    }
    \vspace{-5pt}
    \label{fig:qual}
\end{figure}

\begin{table*}[!t]
    \centering
    \small
    \setlength{\tabcolsep}{8pt}
    \caption{
        \textbf{Effect of trajectory inputs and question alignment on DSI-S.}
        The gains from relative over world trajectories and the drop under Zero Geometry support the benefit of question alignment and the model's use of motion evidence, respectively.
        \textbf{Bold} and \underline{underline} denote the best and second-best scores within each category.
    }
    \vspace{-5pt}
    \resizebox{\textwidth}{!}{%
    \begin{tabular}{l|l|cc|cccccc|c}
        \toprule
        \multirow{2}{*}{Model}
        & \multirow{2}{*}{Method}
        & \multirow{2.3}{*}{Train Trj.}
        & \multirow{2.3}{*}{Inference Trj.}
        & \multicolumn{2}{c}{Object--Scene}
        & \multicolumn{2}{c}{Observer--Scene}
        & \multicolumn{2}{c|}{Observer--Object}
        & \multirow{2}{*}{Overall} \\
        \cmidrule(lr){5-6}
        \cmidrule(lr){7-8}
        \cmidrule(lr){9-10}
        & & &
        & Fixed-Obs. & Dyn-Obs.
        & Static-Scene & Dyn-Scene
        & Distance & Orientation & \\
        \midrule

        & Zero-shot
        & -- & --
        & 36.4 & 38.3 & 30.3 & 34.7
        & 44.6 & 30.3 & 36.0 \\
        \cmidrule{2-11}
        & SFT Baseline
        & -- & --
        & 44.9 & \underline{43.7} & 26.5 & 32.1
        & \textbf{77.2} & 45.3 & 40.7 \\
        & World Trajectory
        & World & World
        & \underline{45.1} & 43.6
        & \underline{39.3} & \underline{45.6}
        & \underline{75.7} & 46.8 & \underline{46.5} \\
        & Zero Geometry
        & Relative & --
        & 44.9 & 42.2 & 25.9 & 31.7
        & 75.2 & \underline{47.4} & 39.9 \\
        \rowcolor{blue}
        \cellcolor{white}\multirow{-5}{*}{Qwen3.5-2B}
        & \textbf{\ours}
        & Relative & Relative
        & \textbf{50.7} & \textbf{49.3}
        & \textbf{52.0} & \textbf{58.8}
        & 75.5 & \textbf{50.9} & \textbf{54.9} \\
        \midrule

        & Zero-shot
        & -- & --
        & 36.8 & 42.4 & 31.3 & 32.3
        & 60.9 & 38.5 & 38.5 \\
        \cmidrule{2-11}
        & SFT Baseline
        & -- & --
        & \underline{48.4} & 46.0 & 35.1 & 34.8
        & \underline{86.8} & 47.6 & 44.6 \\
        & World Trajectory
        & World & World
        & 47.6 & 45.8
        & \underline{41.1} & \underline{45.1}
        & 86.6 & 48.2 & \underline{48.5} \\
        & Zero Geometry
        & Relative & --
        & 48.2 & \underline{46.6} & 32.4 & 33.7
        & \underline{86.8} & \underline{48.2} & 44.1 \\
        \rowcolor{blue}
        \cellcolor{white}\multirow{-5}{*}{Qwen3.5-4B}
        & \textbf{\ours}
        & Relative & Relative
        & \textbf{55.5} & \textbf{55.4}
        & \textbf{53.3} & \textbf{62.2}
        & \textbf{87.0} & \textbf{53.2} & \textbf{59.6} \\
        \midrule

        & Zero-shot
        & -- & --
        & 39.3 & 44.0 & 38.5 & 39.9
        & 67.9 & 43.5 & 43.4 \\
        \cmidrule{2-11}
        & SFT Baseline
        & -- & --
        & 49.3 & 44.6 & \underline{50.9} & 40.0
        & \underline{88.4} & \underline{50.9} & 48.2 \\
        & World Trajectory
        & World & World
        & \underline{49.5} & 44.7
        & 50.3 & \underline{42.8}
        & \textbf{88.8} & 49.1 & \underline{49.0} \\
        & Zero Geometry
        & Relative & --
        & 49.1 & \underline{47.5} & 42.6 & 37.4
        & 87.9 & 47.9 & 47.1 \\
        \rowcolor{blue}
        \cellcolor{white}\multirow{-5}{*}{Qwen3.5-9B}
        & \textbf{\ours}
        & Relative & Relative
        & \textbf{58.8} & \textbf{56.5}
        & \textbf{62.5} & \textbf{67.8}
        & 88.0 & \textbf{52.4} & \textbf{63.3} \\
        \bottomrule
    \end{tabular}%
    }
    \label{tab:abl_components_dsi}
\end{table*}

\subsection{Qualitative Results}
\label{sec:qual}

Fig.~\ref{fig:qual} compares \ours with the baselines.
Using a question-aligned relative trajectory, \ours correctly identifies the man's backward movement relative to his starting position and orientation, while the baselines confuse it with forward movement.
This example illustrates how grounding the required perspective and expressing motion as a relative trajectory enable more effective use of motion evidence for 4D QA.
Additional qualitative results are provided in Appendix~\ref{sec:suppl_qual}.

\subsection{Analysis}
\label{sec:analysis}

\paragraph{Ablations on \ours components.}
Tab.~\ref{tab:abl_components_dsi} examines the use of trajectory evidence and the benefit of question-aligned perspectives.
World Trajectory expresses the predicted target's motion in fixed world coordinates, mainly benefiting Observer--Scene tasks where the anchored camera pose provides a reference for camera displacement relative to the scene.
It remains competitive on Observer--Object Distance, where strong SFT performance leaves limited room for gains.
However, it offers little consistent improvement over SFT on Object--Scene and Orientation, which still require \textit{interpreting} world-coordinate motion from the question's perspective.
These selective benefits are consistent with the limited overall gains in Sec.~\ref{sec:motivation}.
\ours achieves broader gains across object motion, camera motion, and relative orientation, supporting the value of question-aligned references for QA.
The performance drop under Zero Geometry, which removes trajectory information, indicates that \ours uses the motion evidence.

\begin{table}[t]
    \centering
    \small
    \setlength{\tabcolsep}{10pt}
    \caption{
    \textbf{Effect of grounding and trajectory accuracy.}
    }
    \vspace{-5pt}
    \resizebox{0.7\columnwidth}{!}{%
    \begin{tabular}{c|c|c}
        \toprule
        Grounding & Trajectory & BEDLAM2-Val \\
        \midrule
        Predicted & Predicted & 80.4 \\
        GT & Predicted & 83.9 \\
        Predicted & GT & 82.3 \\
        GT & GT & 87.0 \\
        \bottomrule
    \end{tabular}%
    }
    \label{tab:grounding_performance}
\end{table}
\begin{table}[t]
    \centering
    \small
    \setlength{\tabcolsep}{12pt}
    \caption{
        \textbf{Comparison of trajectory input formulations.}
    }
    \vspace{-5pt}
    \resizebox{0.6\columnwidth}{!}{%
    \begin{tabular}{l|c}
        \toprule
        Input formulation & DSI-S \\
        \midrule
        No Trajectory & 44.6 \\
        Rule-based Summary & 51.7 \\
        \rowcolor{blue}
        \trajectoryqa & \textbf{56.7} \\
        \bottomrule
    \end{tabular}%
    }
    \vspace{-10pt}
    \label{tab:input_formulation}
\end{table}

\paragrapht{Effect of grounding and trajectory accuracy.}
To assess how the quality of relative trajectory affects QA, we independently replace grounding outputs and D4RT trajectory estimates with ground-truth on BEDLAM2-Val (Tab.~\ref{tab:grounding_performance}).
Even with ground-truth (GT) 3D trajectories, correcting grounding improves accuracy, highlighting the importance of identifying the correct target and reference coordinate.
Improving trajectory estimates also benefits both grounding settings, with GT for both yielding the best performance.
These results indicate that \ours effectively uses more accurate relative trajectories to improve QA performance.

\paragrapht{Comparison of trajectory input strategies.}
Tab.~\ref{tab:input_formulation} compares SFT (No Trajectory), rule-based directional summaries, and \trajectoryqa under matched QA supervision with only relative position input $\mathbf{x}_t$.
Both trajectory variants use the same relative 3D motion.
The gains from rule-based summaries over SFT alone show that geometric motion cues complement visual observations.
\trajectoryqa further outperforms the rule-based variant, suggesting that learning from 3D motion sequences enables more effective use of question-relevant geometry than learning from predefined directional summaries.

\section{Conclusion}

We investigate how 3D trajectories should be expressed to help MLLMs learn to use motion evidence for 4D QA.
Our controlled study shows that expressing trajectories from the question's perspective enables more effective QA learning than world-coordinate inputs.
Building on this finding, we present \ours, which grounds the target and perspective to construct relative trajectories and learns to use them alongside visual evidence.
Experiments on DSI-Bench and VLM4D demonstrate consistent improvements across multiple MLLM backbones, with ablations supporting both question alignment and learned trajectory use.

\section*{LLM Usage Statement}

The authors wrote all initial drafts and used GPT (OpenAI) and Claude (Anthropic) to refine the text, obtain manuscript feedback, search for related literature, and polish descriptions of prior work.
ChatGPT was also used to generate baseline code for our pipeline and assist with figure preparation.
GPT-6.1-Sol and GPT-6-Astra were used to generate QA annotations and perform additional verification of these annotations.
The authors independently developed the research ideas, designed the experiments, analyzed the results, and drew the conclusions.

\clearpage

\onecolumn

\renewcommand{\theHsection}{appendix.\arabic{section}}

\setcounter{section}{0}
\setcounter{table}{0}
\setcounter{figure}{0}
\renewcommand{\thesection}{A\arabic{section}}
\renewcommand{\thefigure}{A\arabic{figure}}
\renewcommand{\thetable}{A\arabic{table}}

\begin{center}
    \Large \textbf{\ourstitle}\\[0.5em]
    \Large \textbf{-- Appendix --}\\[3em]
\end{center}

\makeatletter

\newcommand{\suppltocsection}[2]{%
    \par\addvspace{0.6em}%
    \begingroup
        \c@tocdepth=2\relax
        \bfseries
        \@dottedtocline{1}{0em}{2.8em}{%
            \numberline{\hyperref[#1]{\ref*{#1}}}%
            \hyperref[#1]{#2}%
        }{\hyperref[#1]{\pageref*{#1}}}%
    \endgroup
}

\newcommand{\suppltocsubsection}[2]{%
    \begingroup
        \c@tocdepth=2\relax
        \@dottedtocline{2}{1.5em}{3.5em}{%
            \numberline{\hyperref[#1]{\ref*{#1}}}%
            \hyperref[#1]{#2}%
        }{\hyperref[#1]{\pageref*{#1}}}%
    \endgroup
}

\makeatother

\noindent
In this supplementary material, we provide additional implementation details, dataset descriptions, analyses, and qualitative results that complement the main paper.

\section*{Contents}

\begingroup
\setlength{\parskip}{0pt}
\setlength{\baselineskip}{14pt}

\suppltocsection{sec:suppl_implementation_details}
    {Experimental Details}
\suppltocsubsection{sec:suppl_motivation_setup}
    {Motivation study setup}
\suppltocsubsection{sec:suppl_training_strategy}
    {Training strategy}
\suppltocsubsection{sec:suppl_optim}
    {Optimization settings}

\suppltocsection{sec:suppl_additional_implementation}
    {Method Details}
\suppltocsubsection{sec:suppl_rotation_decoder}
    {Rotation decoder}
\suppltocsubsection{sec:suppl_relative_trajectory}
    {Relative trajectory construction}
\suppltocsubsection{sec:suppl_trajectory_features}
    {Trajectory features and normalization}

\suppltocsection{sec:suppl_annotation_pipeline}
    {Dataset Details}
\suppltocsubsection{sec:suppl_grounding_annotations}
    {Grounding annotations}
\suppltocsubsection{sec:suppl_qa_annotations}
    {QA annotations}
\suppltocsubsection{sec:suppl_annotation_checks}
    {Annotation checks and data splits}

\suppltocsection{sec:suppl_experiments}
    {Additional Experiments}
\suppltocsubsection{sec:suppl_trajectory_necessity}
    {Accuracy by Relative Trajectory Necessity}
\suppltocsubsection{sec:suppl_input_components}
    {Input component ablation}
\suppltocsubsection{sec:suppl_input_formulations}
    {Input formulation ablation}

\suppltocsection{sec:suppl_qual}
    {Qualitative Results}
\suppltocsubsection{sec:suppl_qual_reference_modes}
    {Dynamic and static references}
\suppltocsubsection{sec:suppl_qual_perspective}
    {Question-aligned perspective grounding}
\suppltocsubsection{sec:suppl_qual_transformations}
    {Spatiotemporal transformations}
\suppltocsubsection{sec:suppl_qual_dynamic_scenes}
    {Motion in dynamic scenes}
\suppltocsubsection{sec:suppl_qual_predicted_geometry}
    {Robustness to predicted geometry}

\suppltocsection{sec:suppl_limitations}
    {Limitations and Future Work}

\endgroup

\twocolumn

\section{Implementation Details: Experiments}
\label{sec:suppl_implementation_details}

The ablations in Tabs.~\ref{tab:grounding_performance} and ~\ref{tab:input_formulation} of the main paper use Qwen3.5-4B as the QA backbone.
We use 8 NVIDIA A100 GPUs for all training and inference runs.

\subsection{Experimental Setup for Motivation}
\label{sec:suppl_motivation_setup}

For the controlled study in Sec.~\ref{sec:motivation} of the main paper, we construct questions from BEDLAM2~\cite{BEDLAM2} using ground-truth camera poses, 3D human trajectories, and body orientations.
We use 16,881 questions for training and 1,425 for validation.
The validation set, BEDLAM2-Val, spans nine question types covering position, displacement, distance, speed, and combinations of these properties.
Sec.~\ref{sec:suppl_annotation_pipeline} details how we construct the QA dataset.

For each of the four conditions in Fig.~\ref{fig:motivation} of the main paper, we independently fine-tune Qwen3.5-4B~\cite{Qwen3.5} with LoRA~\cite{LoRA}.
All four use the same 32 frames, question, and answer choices.
The SFT (w/o Trajectory) baseline uses these inputs alone.
The three trajectory variants also use the same ground-truth target sampled at the same 16 timesteps.

\textbf{World} provides the target's world-coordinate position $\mathbf p_t$ and two displacements, $\mathbf p_t-\mathbf p_{t_0}$ from the first valid timestep $t_0$ and $\mathbf p_t-\mathbf p_{t-1}$ from the preceding timestep.
\textbf{World + origin + $\mathbf R$} adds the reference origin $\mathbf o_t$ and the nine entries of the reference orientation matrix as separate inputs at each timestep.
For questions that use a person’s orientation as the reference, we construct the axes from the person’s ground-truth heading.
\textbf{Relative} uses the same origin and axes to transform the target position into the question's reference frame.
Let $\mathbf C_t$ denote the reference axes expressed in world coordinates.
We compute $\mathbf x_t=\mathbf C_t^\top(\mathbf p_t-\mathbf o_t)$ and then form both displacements in that frame, $\mathbf x_t-\mathbf x_{t_0}$ and $\mathbf x_t-\mathbf x_{t-1}$.

For each example, we compute a single root mean square (RMS) scale from the target's sampled positions in world coordinates.
All three trajectory variants use this scale to normalize spatial quantities, including positions and displacements.
The reference orientation matrix retains its unit axes.
An MLP shared across timesteps maps each timestep's trajectory features to one token.
We train each model for three epochs (800 updates) with a global batch size of 64 and evaluate on all 1,425 validation questions every 80 updates.
Fig.~\ref{fig:motivation} reports the peak validation accuracy for each condition.

\subsection{Training Strategy}
\label{sec:suppl_training_strategy}

\begin{table*}[!t]
    \centering
    \small
    \setlength{\tabcolsep}{10pt}
    \caption{
    \textbf{Training stages for grounding and QA.}
    The grounding rows list supervision targets.
    The QA rows list the trajectory input used for answer supervision.
    }
    \resizebox{\textwidth}{!}{%
        \begin{tabular}{lllll}
            \toprule
            \textbf{Module}
            & \textbf{Stage}
            & \textbf{Training data}
            & \textbf{Supervision / QA input}
            & \textbf{Epochs} \\
            \midrule
            \multirow{2}{*}{\textbf{Grounding}}
            & Pretraining
            & BEDLAM2
            & Body rotations in camera coordinates
            & 1 Epoch \\
            & Joint training
            & BEDLAM2 + Real
            & Structured fields, Object masks, and Rotations
            & 3 Epochs \\
            \midrule
            \multirow{2}{*}{\textbf{QA}}
            & Warmup
            & BEDLAM2
            & Ground-truth relative trajectories
            & 1 Epoch \\
            & Mixed training
            & BEDLAM2 + Real
            & Predicted relative trajectories
            & 1 Epoch \\
            \bottomrule
        \end{tabular}%
    }
    \label{tab:suppl_training_stages}
\end{table*}
\begin{table}[!ht]
    \centering
    \small
    \setlength{\tabcolsep}{10pt}
    \caption{
    \textbf{Optimization settings.}
    The two grounding learning rates correspond to Stages 1 and 2. The two QA warmup lengths correspond to synthetic and mixed training.
    }
    \resizebox{\columnwidth}{!}{%
    \begin{tabular}{lcc}
        \toprule
        \textbf{Setting} & \textbf{Grounding} & \textbf{QA} \\
        \midrule
        AdamW $(\beta_1,\beta_2)$ & $(0.9,0.999)$ & $(0.9,0.99)$ \\
        Weight decay & $0.01$ & $0$ \\
        LoRA rank / $\alpha$ & $16$ / $32$ & $32$ / $64$ \\
        LoRA learning rate & $3{\times}10^{-5}$ / $10^{-5}$ & $5{\times}10^{-5}$ \\
        Learning rate decay & Cosine & Linear \\
        Warmup updates & $25$ & $26$ / $19$ \\
        \bottomrule
    \end{tabular}%
    }
    \label{tab:suppl_optimization}
\end{table}

\paragraph{Grounding training.}
Tab.~\ref{tab:suppl_training_stages} summarizes the two stages for each module.
We initialize joint training of the \groundingmodule from the pretrained checkpoint.
In Stage 1, we sample 13,458 person tracks with replacement per epoch.
We draw 70\% from tracks whose maximum rotation is at least $90^\circ$ in world or camera coordinates, and 30\% from the remaining tracks.
In Stage 2, we train the grounding module with the questions and grounding labels.
\texttt{Dynamic} and \texttt{Static} references use the same per-frame rotation targets.
We omit $\mathcal L_{\mathrm{rot}}$ and $\mathcal L_{\mathrm{temp}}$ on real videos, which lack ground-truth orientations.
Sec.~\ref{sec:suppl_annotation_pipeline} reports the QA dataset counts separately.

\paragrapht{QA training.}
During warmup, BEDLAM2 annotations and geometric operators supply the target, reference fields, body or camera positions, and reference heading.
For mixed training, we precompute the structured fields, entity masks, and reference rotations with the grounding module.
D4RT~\cite{D4RT} supplies the object trajectory and camera poses for both sources.
We keep the grounding module and D4RT fixed while training \trajectoryqa.
At evaluation, we predict the target, references, and anchor timesteps.

\subsection{Optimization Settings}
\label{sec:suppl_optim}

All stages use AdamW, with a batch size of 128.
Tab.~\ref{tab:suppl_optimization} gives the optimizer and adapter settings for each module.

\paragrapht{Optimization : Grounding.}
In Stage 1, we train the rotation decoder at $10^{-4}$.
In Stage 2, the rotation and SAM2 mask decoders share the LoRA learning rate, and the new heads and segmentation projection use $10^{-4}$.
We freeze the SAM2 image encoder and set the temporal rotation loss weight to $\lambda=0.25$.

\paragrapht{Optimization : QA.}
We train the trajectory MLP at $3\times10^{-4}$, clip gradients at 1, and initialize a fresh optimizer for each stage.

\section{Implementation Details: \ours}
\label{sec:suppl_additional_implementation}

In this section, we describe the detailed architecture and design choice of \ours.

\subsection{Details about Rotation Decoder}
\label{sec:suppl_rotation_decoder}

\begin{figure}[!t]
    \centering
    \includegraphics[width=0.9\columnwidth]{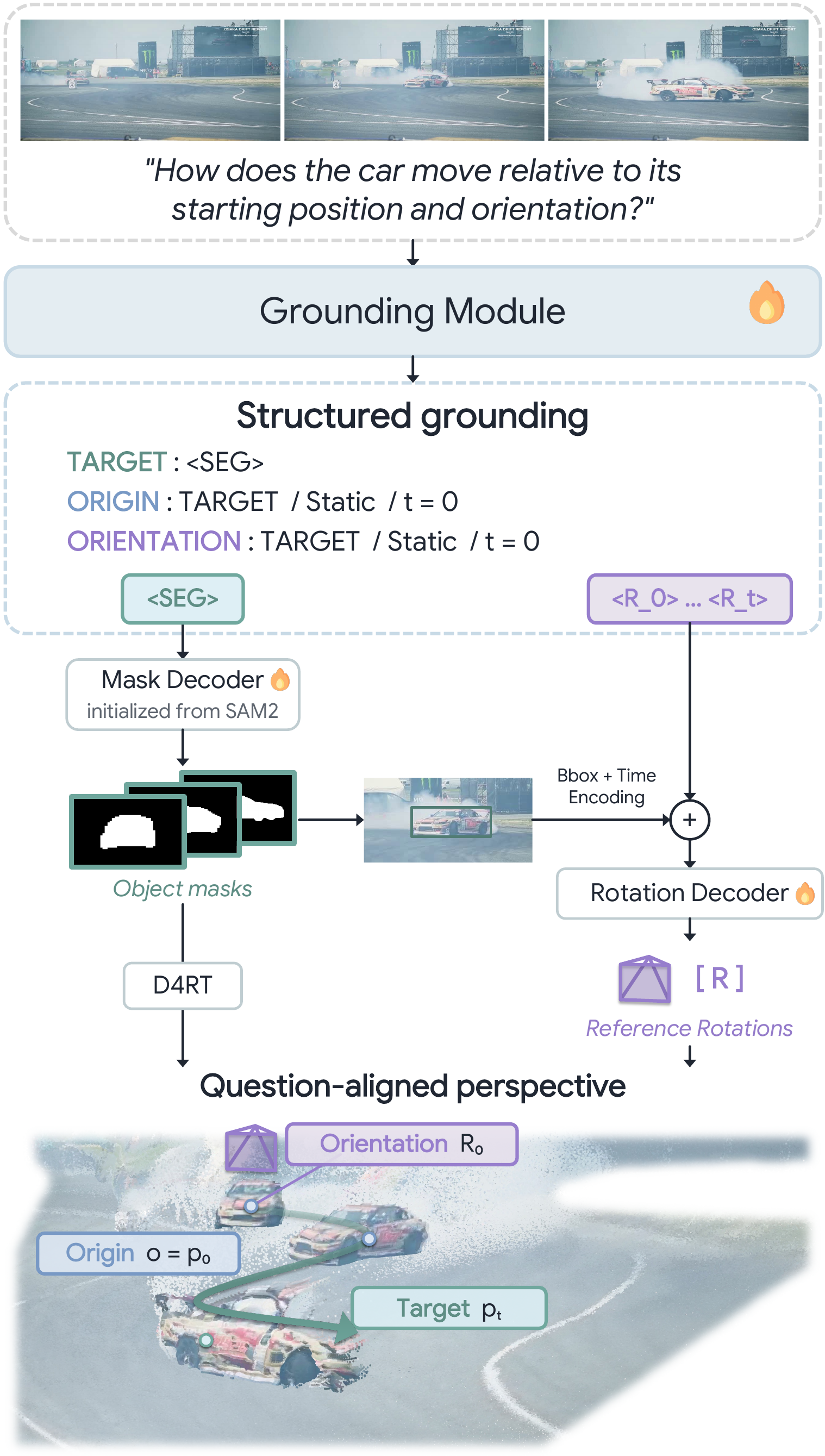}
    \caption{\textbf{Detailed architecture of the grounding module.}
    }
    \label{fig:suppl_arch}
\end{figure}

The architecture of the grounding module is illustrated in Fig.~\ref{fig:suppl_arch}.
After the structured fields, the \groundingmodule appends a \texttt{Frame $t$: <R>} query for each sampled frame.
The query attends to the visual features of the two-frame temporal patch containing frame $t$.
Conditioned on the timestep and, for an object reference, its bounding box, the decoder predicts a 6D rotation representation~\cite{zhou2019continuity} that we orthogonalize to obtain $\mathbf R_t$ in current camera coordinates.

\paragrapht{Camera and world reference orientations.}
The same decoder supplies $\mathbf R_t$ in Eq.~\ref{eq:reference_orientation} for both \texttt{CAM} and \texttt{WORLD}.
For \texttt{CAM}, the reference axes follow the camera's right, down, and forward directions.
The decoder receives no object bounding box and is supervised against the identity matrix.
For \texttt{WORLD}, the decoder predicts the full 3D world-reference axes, including their horizontal directions.

\subsection{Relative Trajectory Construction}
\label{sec:suppl_relative_trajectory}

\paragraph{Mask-guided position estimation.}
Following LISA~\cite{LISA}, we project each \texttt{<SEG>} token's hidden state into sparse SAM2~\cite{SAM2} prompts shared across frames.
We sample point queries inside the resulting object masks and track them in 3D with D4RT~\cite{D4RT}.
We retain points with finite coordinates and confidence, visibility probability above $0.5$, and an in-bounds image projection inside the predicted mask.
At least four points are required for a valid estimate.
We average their 3D and image-plane coordinates with equal weights.
For \texttt{CAM}, we use the estimated camera center.

\paragrapht{Reference origin and axes.}
The origin and orientation have independent temporal modes.
For a \texttt{Static} reference, \texttt{ORIGIN\_T} and \texttt{ORIENTATION\_T} specify the respective anchor timesteps $t_{\mathrm{org}}$ and $t_{\mathrm{ori}}$.
Let $\mathbf r_t$ denote the selected origin's position in the common reconstruction frame.
We set
\begin{equation}
    \mathbf o_t =
    \begin{cases}
        \mathbf r_t & \texttt{Dynamic},\\
        \mathbf r_{t_{\mathrm{org}}} & \texttt{Static}.
    \end{cases}
    \label{eq:reference_origin}
\end{equation}
Let $\mathbf F_t$ rotate vectors from current camera coordinates into the reconstruction frame.
The reference axes are
\begin{equation}
    \mathbf C_t =
    \begin{cases}
        \mathbf F_t\mathbf R_t & \texttt{Dynamic},\\
        \mathbf F_{t_{\mathrm{ori}}}\mathbf R_{t_{\mathrm{ori}}} & \texttt{Static}.
    \end{cases}
    \label{eq:reference_orientation}
\end{equation}
For a \texttt{WORLD} origin, $\mathbf o_t=\mathbf 0$.
For axis-independent quantities such as distance to the origin or speed in a fixed frame, the structured output omits \texttt{ORIENTATION}.
We denote this case by \texttt{Not Required} and use $\mathbf C_t=\mathbf I$.

\begin{figure*}[!t]
    \centering
    \includegraphics[width=1.0\textwidth]{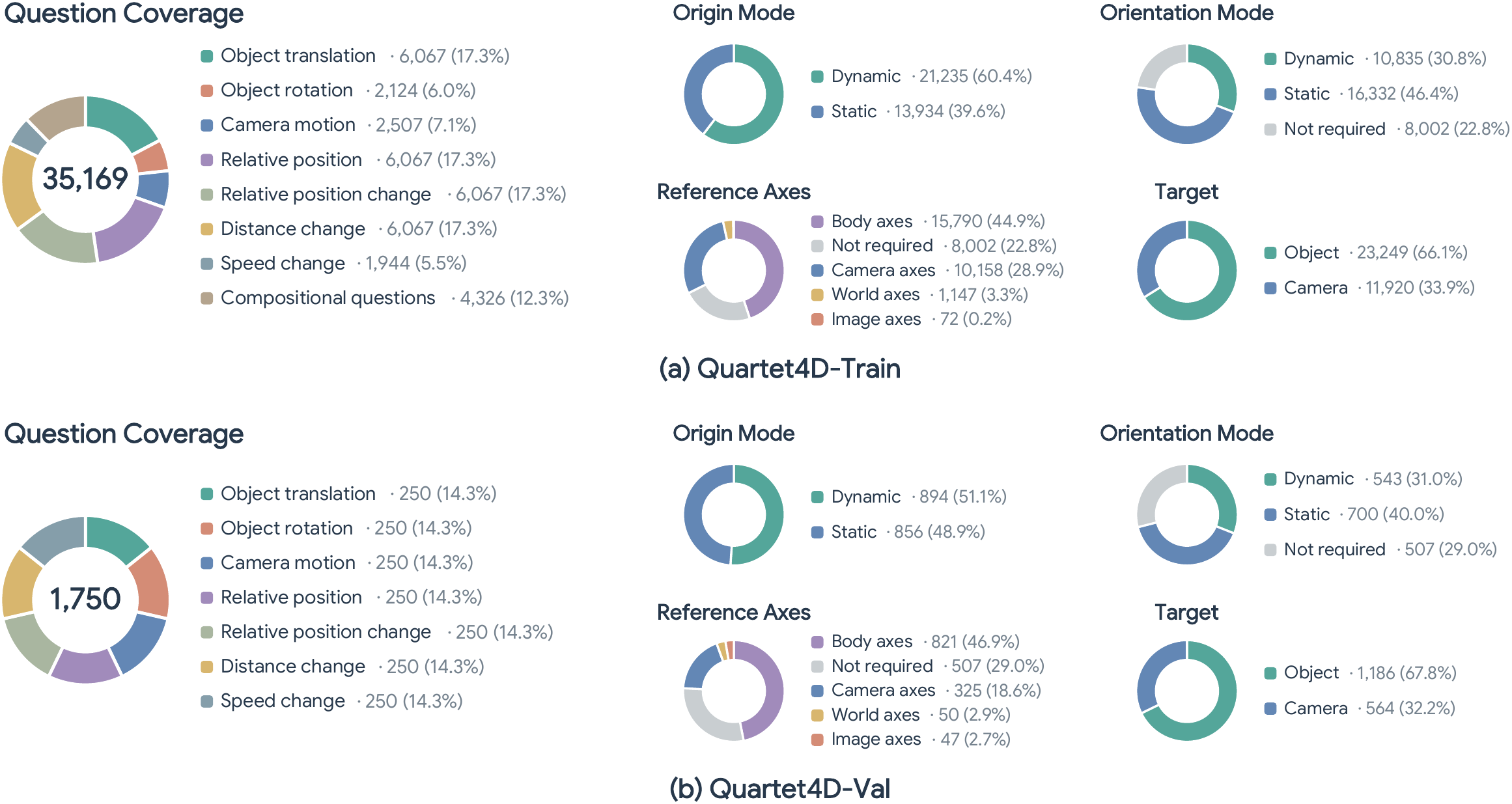}
    \caption{
    \textbf{Detailed statistics in \ourdataset and \ourval.}
    The five panels show question coverage, origin mode, orientation mode, reference axes, and target.
    }
    \label{fig:suppl_dataset_statistics}
\end{figure*}

\subsection{Trajectory Features and Normalization}
\label{sec:suppl_trajectory_features}

\paragraph{Feature validity.}
A relative position is valid when the target and origin positions, the target's image-plane coordinates, and any required reference basis are available and finite.
For a \texttt{Static} origin or orientation, we check the corresponding position or basis at its anchor timestep.
Both displacement terms require valid endpoint positions, and the adjacent-step difference also requires a positive time interval.
We fill missing coordinates with zeros and mark them with validity indicators.

\paragrapht{Spatial normalization.}
We multiply both displacement terms by a fixed gain of $10$, then divide the relative positions and both displacement terms by the root mean square (RMS) magnitude of the valid relative positions over all target and time slots for the question.
We use a scale of one if the question has no valid positions or their RMS magnitude is zero.
The normalized features preserve distance ratios and relative speed changes within a trajectory.
Two questions about the same clip can have different scales when they use different references.

\paragrapht{QA input sequence.}
We insert the trajectory tokens in temporal order after the video tokens and before the question and answer options.
The validity gate multiplies the MLP output, so invalid timesteps retain their sequence positions as zero embeddings.

\section{Details about \ourdataset and \ourval}
\label{sec:suppl_annotation_pipeline}

\begin{figure*}[!t]
    \centering
    \includegraphics[width=\textwidth]{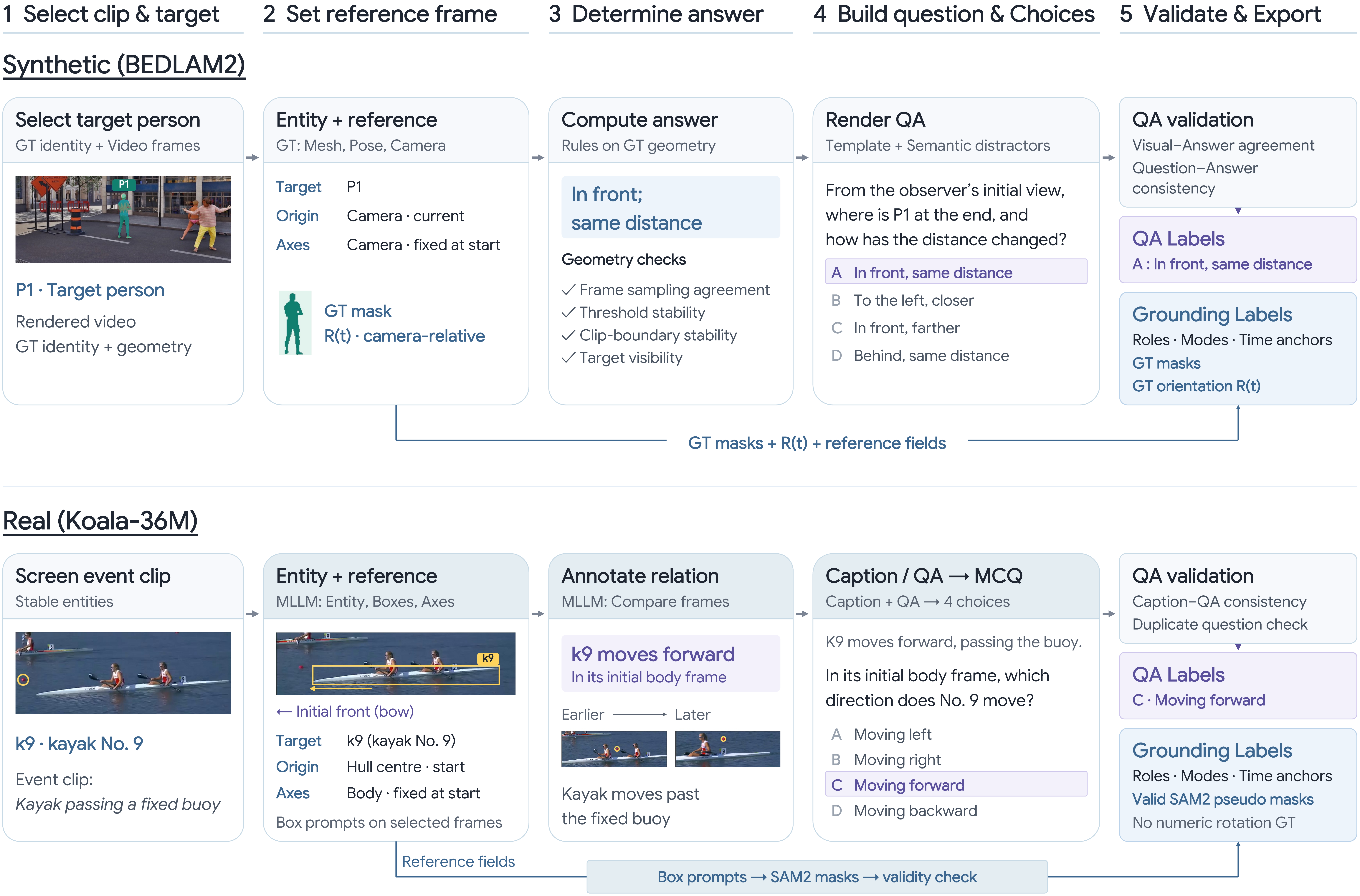}
    \caption{\textbf{Dataset annotation pipeline.}
    Both branches generate 4D questions and answers about a target entity in a specified reference frame.
    For synthetic videos (BEDLAM2), answers are computed from ground-truth geometry and person trajectories.
    For real videos (Koala-36M), answers are derived from entity and motion annotations supported by video frames.
    The generated QA pairs are checked before export.
    }
    \label{fig:suppl_dataset_annotation}
\end{figure*}

Fig.~\ref{fig:suppl_dataset_statistics} summarizes question types, targets, and reference frames in \ourdataset and \ourval.
\ourdataset contains 35,169 questions across eight types from 8,558 video clips, while \ourval contains 250 questions evenly for each of seven types.
Both splits cover dynamic and static reference conditions, with body axes serving as the most common orientation reference.
Objects are the target in roughly two-thirds of each split; 23,249 of 35,169 training questions and 1,186 of 1,750 validation questions.
The remaining questions target the camera.
The detailed annotation pipeline is illustrated in Fig.~\ref{fig:suppl_dataset_annotation}.

\subsection{Grounding Annotations}
\label{sec:suppl_grounding_annotations}

In BEDLAM2, the question metadata supplies the target, origin, orientation, temporal modes, and anchor indices.
Rendered instance masks identify the referenced people, and camera and body poses give the full 3D rotation targets.
For Koala-36M, video annotations identify the entities, visible boxes, reference roles, and timestamps.
We use the boxes to obtain SAM2 pseudo-masks and supervise segmentation only where a valid mask is available.
The real clips supply no numerical rotation targets.

The reference-axis labels in Fig.~\ref{fig:suppl_dataset_statistics} describe the questions.
Body axes refer to an entity, while image-plane directions use the camera-axis representation.
A travel direction can define an axis cue in the annotation.
These cues do not introduce additional decoder classes.

\subsection{QA Annotations}
\label{sec:suppl_qa_annotations}

\paragraph{BEDLAM2.}
For each interval, we compute the answer from ground-truth trajectories in the reference frame specified by the question.
For example, the question in Fig.~\ref{fig:suppl_dataset_annotation} uses the observer's current position as the origin and fixes the axes to the initial view.
The target's final position in this frame and the change in its distance from the observer determine the answer.
A deterministic template renders the question, the correct choice, and three distractors.
A blind visual reviewer checks whether the relevant motion is visible in the sampled frames, and a semantic reviewer checks the wording and choices against the verified geometric facts.

\paragraph{Koala-36M.}
We screen timestamped frames for intervals in which an identifiable entity moves, a spatial relation changes, or the camera moves relative to the scene.
A single annotation prompt refines each interval, identifies the target and reference frame, and links the observed motion to evidence frames, captions, and QA pairs.
For example, the bow and stern of the white kayak in Fig.~\ref{fig:suppl_dataset_annotation} establish its initial forward axis. Its subsequent motion along this axis supports the answer \emph{moving forward}.
We then convert visually supported QA pairs into four-choice questions, preserving the reference frame and answer.

\begin{figure*}[t]
    \centering
    \includegraphics[width=\textwidth]{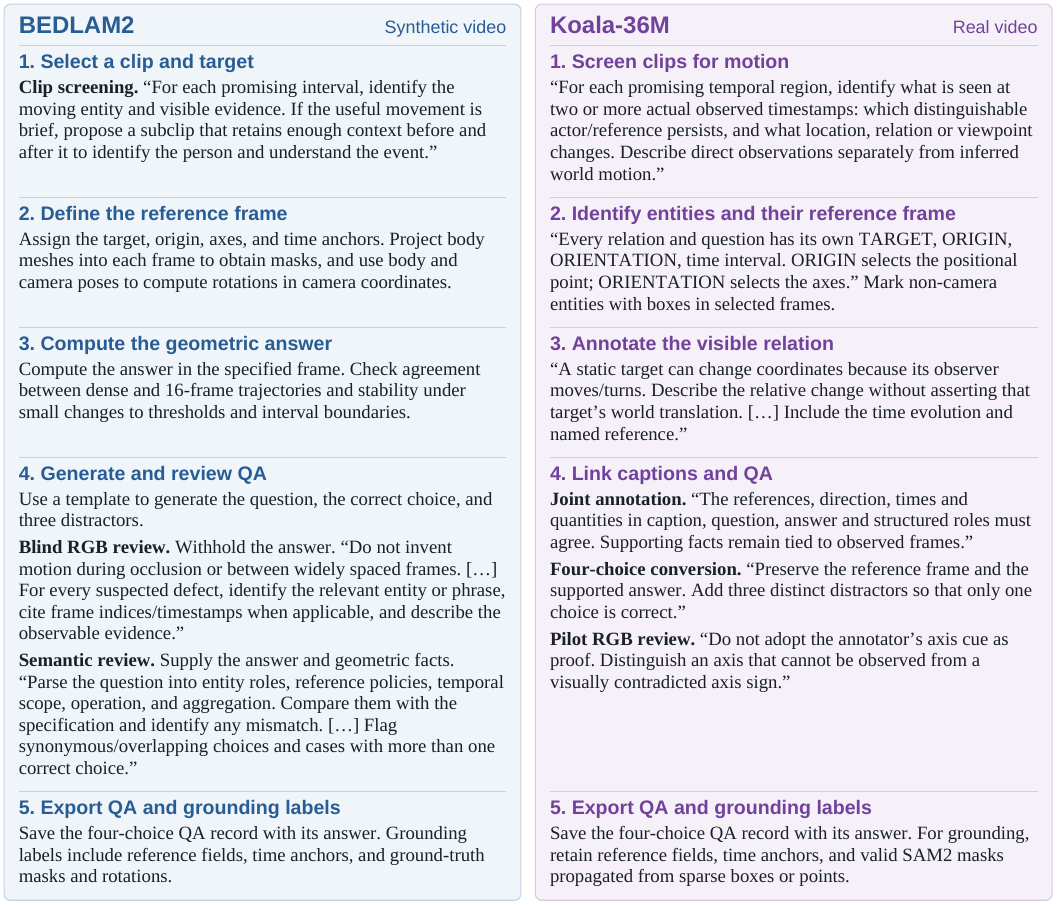}
    \caption{
    \textbf{Annotation prompts and processing steps.}
    The five stages of each branch follow Fig.~\ref{fig:suppl_dataset_annotation}.
    Koala-36M stages 2-4 are proceeded on a single annotation prompt, followed by a separate Multiple Choice Question (MCQ) conversion step.
    [\ldots] indicate omissions from the original prompts.
    }
    \label{fig:suppl_annotation_prompts}
\end{figure*}

We use GPT-6.1-Sol and GPT-6-Astra for QA annotation and verification.
Fig.~\ref{fig:suppl_annotation_prompts} shows the core instructions alongside the corresponding stages of dataset annotation construction.

\subsection{Annotation Checks and Data Splits}
\label{sec:suppl_annotation_checks}

For BEDLAM2, we check that the answer agrees between dense and 16-frame samples and remains stable when decision thresholds are scaled by $0.9$ or $1.1$ and interval boundaries move inward by 0.1 seconds.
For directional questions, we check agreement between heading-based and full-rotation labels.
Separate checks assess visual evidence and the semantic consistency of the question, reference, and choices.
For real videos, the annotation records the relevant interval and evidence frames.
We check the English choices for distinct meanings and remove duplicates.
Uncertain cases are flagged separately from visual-supported annotations.

The final \ourdataset and \ourval manifests have no shared question IDs or released clip IDs.
The motivation training and validation splits inherit the BEDLAM2 source and group split and share no source videos, groups, crops, or question IDs.
The BEDLAM2 portions of \ourdataset and \ourval come from the motivation training pool, separate from BEDLAM2-Val.

\section{Additional Experiments}
\label{sec:suppl_experiments}

\subsection{Accuracy by Relative Trajectory Necessity}
\label{sec:suppl_trajectory_necessity}

\begin{figure*}[!ht]
    \centering
    \includegraphics[width=\textwidth]{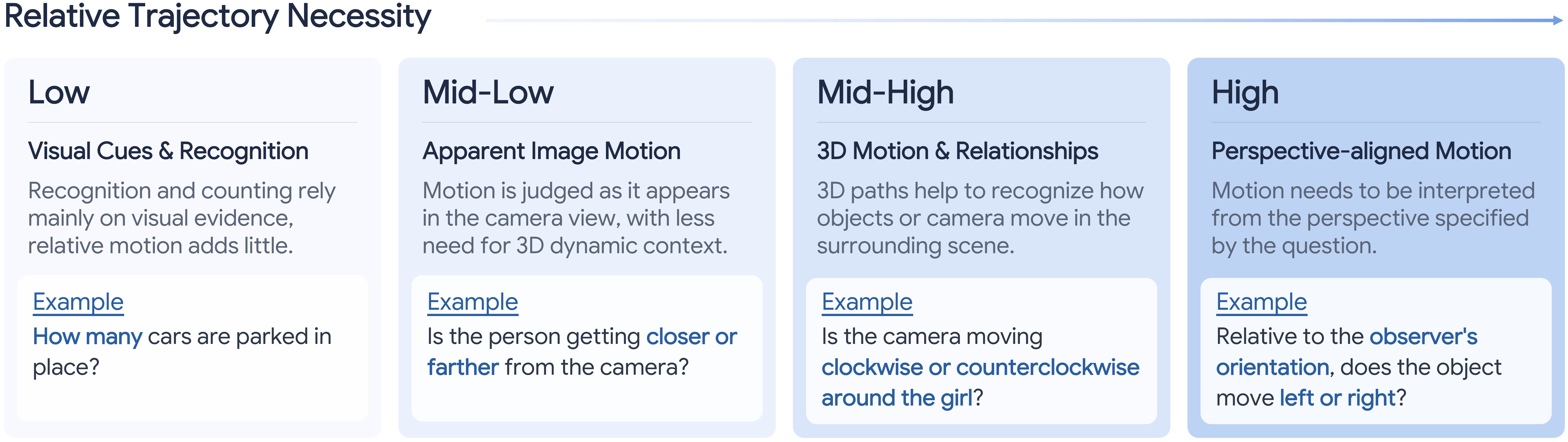}
    \caption{
    \textbf{Perspective awareness in 4D QA.}
    The four levels group questions by the evidence needed to answer them, from visual recognition (Low) to reasoning about motion in a question-aligned coordinate system (High).
    Each level includes an example question.
    }
    \vspace{15pt}
    \label{fig:suppl_category}
\end{figure*}

We examine how the benefit of question-aligned relative trajectories varies with the perspective required to answer a question.
We use GPT-6-Astra to group questions from VLM4D and DSI-S into four levels of relative trajectory necessity according to the criteria in Fig.~\ref{fig:suppl_category}.
\textbf{Low} questions can often be answered from appearance alone, while \textbf{Mid-Low} questions can often be answered from motion in the image plane.
\textbf{Mid-High} questions involve 3D motion or changing spatial relationships, such as the direction of camera's rotation.
\textbf{High} questions require interpreting position or motion in the reference coordinate specified by the question, such as a person's body orientation.

Most questions in VLM4D (Tab.~\ref{tab:suppl_category_quan_vlm4d}) fall in the Mid-Low group, which therefore carries the most weight in the overall accuracy.
Across VLM4D and DSI-S (Tab.~\ref{tab:suppl_category_quan_vlm4d} and Tab.~\ref{tab:suppl_category_quan_dsi}), \ours achieves the highest accuracy in the Mid-High and High groups.
These results suggest that question-aligned relative trajectories help models reason about motion and changing spatial relationships in 3D.
By expressing the target's motion directly from the perspective required by the question, \ours helps MLLMs use 3D trajectory evidence to answer such perspective-aware 4D questions more accurately.

\begin{table*}[!t]
    \centering
    \small
    \setlength{\tabcolsep}{10pt}
    \vspace{30pt}
    \caption{
        \textbf{Quantitative results on VLM4D by the necessity of relative trajectory.}
        All scores are accuracies, and $N$ denotes the number of questions.
        \textbf{Bold} and \underline{underline} denote the best and
        second-best scores within each backbone and column, respectively.
    }
    \resizebox{\textwidth}{!}{%
    \begin{tabular}{l|l|cccc|c}
        \toprule
        \multirow{2}{*}{Model} & \multirow{2}{*}{Method} & Low & Mid-Low & Mid-High & High & Overall \\
        & & ($N=80$) & ($N=1406$) & ($N=230$) & ($N=100$) & ($N=1816$) \\
        \midrule
        & Zero-shot
        & 47.5 & 56.3 & 63.9 & 62.0 & 57.2 \\
        & SFT Baseline
        & \textbf{58.8} & 60.9 & 68.3 & \underline{72.0} & \underline{62.3} \\
        & World Trajectory
        & \textbf{58.8} & \textbf{63.2} & \underline{69.6}
        & 67.0 & \textbf{64.0} \\
        \rowcolor{blue}
        \cellcolor{white}\multirow{-4}{*}{Qwen3.5-4B}
        & \textbf{\ours}
        & \underline{57.5} & \underline{62.4} & \textbf{71.3}
        & \textbf{76.0} & \textbf{64.0} \\
        \midrule
        & Zero-shot
        & 51.3 & 58.9 & 65.7 & 70.0 & 60.0 \\
        & SFT Baseline
        & \textbf{63.8} & \textbf{63.9} & 72.2
        & \underline{74.0} & \underline{65.5} \\
        & World Trajectory
        & \underline{57.5} & \underline{63.0} & \underline{73.5} & 73.0 & 64.6 \\
        \rowcolor{blue}
        \cellcolor{white}\multirow{-4}{*}{Qwen3.5-9B}
        & \textbf{\ours}
        & \underline{57.5} & \textbf{63.9} & \textbf{74.8}
        & \textbf{79.0} & \textbf{65.9} \\
        \bottomrule
    \end{tabular}%
    }
    \vspace{10pt}
    \label{tab:suppl_category_quan_vlm4d}
\end{table*}

\begin{table*}[!t]
    \centering
    \small
    \setlength{\tabcolsep}{10pt}
    \caption{
        \textbf{Quantitative results on DSI-S by the necessity of relative trajectory.}
        All scores are accuracies, and $N$ denotes the number of questions.
        \textbf{Bold} and \underline{underline} denote the best and
        second-best scores within each backbone and column, respectively.
        ``--'' denotes an empty category.
    }
    \resizebox{\textwidth}{!}{%
    \begin{tabular}{l|l|cccc|c}
        \toprule
        \multirow{2}{*}{Model} & \multirow{2}{*}{Method} & Low & Mid-Low & Mid-High & High & Overall \\
        & & ($N=0$) & ($N=2764$) & ($N=924$) & ($N=3388$) & ($N=7076$) \\
        \midrule
        & Zero-shot
        & -- & 36.1 & 41.2 & 39.7 & 38.5 \\
        & SFT Baseline
        & -- & 42.0 & 49.4 & 45.4 & 44.6 \\
        & World Trajectory
        & -- & \underline{43.3} & \underline{52.8}
        & \underline{51.7} & \underline{48.5} \\
        \rowcolor{blue}
        \cellcolor{white}\multirow{-4}{*}{Qwen3.5-4B}
        & \textbf{\ours}
        & -- & \textbf{45.3} & \textbf{65.3}
        & \textbf{69.7} & \textbf{59.6} \\
        \midrule
        & Zero-shot
        & -- & 42.5 & 43.9 & 43.9 & 43.4 \\
        & SFT Baseline
        & -- & 48.6 & 48.9 & 47.7 & 48.2 \\
        & World Trajectory
        & -- & \underline{48.7} & \underline{50.3}
        & \underline{48.8} & \underline{49.0} \\
        \rowcolor{blue}
        \cellcolor{white}\multirow{-4}{*}{Qwen3.5-9B}
        & \textbf{\ours}
        & -- & \textbf{51.2} & \textbf{66.1}
        & \textbf{72.4} & \textbf{63.3} \\
        \bottomrule
    \end{tabular}%
    }
    \vspace{10pt}
    \label{tab:suppl_category_quan_dsi}
\end{table*}

\subsection{Ablation on Input Components}
\label{sec:suppl_input_components}

Tab.~\ref{tab:suppl_abl_input} examines what the Motion, UV, and Time/Validity features in Tab.~\ref{tab:trajectory_features} of the main paper contribute to the relative XYZ positions.
Motion makes displacement explicit, UV locates the target in the image, and Time/Validity indicates when a position is sampled and whether it is valid.
The validity gate on the projected token remains active in every configuration.
With Qwen3.5-4B, combining Motion, UV and Time/Validity yields the best overall performance on both benchmarks.
The differences across configurations are more pronounced on DSI-S than on VLM4D.

\begin{table}[!t]
    \centering
    \small
    \setlength{\tabcolsep}{10pt}
    \caption{
        \textbf{Ablation on trajectory input components.}
        All configurations include XYZ inputs.
        Checkmarks indicate additional input components.
        }
    \resizebox{\columnwidth}{!}{%
    \begin{tabular}{ccc|cc}
        \toprule
        Motion & UV & Time/Validity
        & DSI-S & VLM4D \\
        \midrule
        & & 
        & 56.7 & 62.1 \\
        $\checkmark$ & &
        & 58.9 & 62.4 \\
        & $\checkmark$ &
        & 57.9 & 63.4 \\
        & & $\checkmark$
        & 56.8 & 62.6 \\
        $\checkmark$ & $\checkmark$ &
        & 56.9 & 62.3 \\
        $\checkmark$ & & $\checkmark$
        & 57.0 & 63.3 \\
        & $\checkmark$ & $\checkmark$
        & 58.7 & 63.4 \\
        \midrule
        \rowcolor{blue}
        $\checkmark$ & $\checkmark$ & $\checkmark$
        & \textbf{59.6} & \textbf{64.0} \\
        \bottomrule
    \end{tabular}%
    }
    \label{tab:suppl_abl_input}
\end{table}

\begin{table}[!t]
    \centering
    \small
    \setlength{\tabcolsep}{5pt}
    \caption{
        \textbf{Comparison of input formulations and QA supervision.}
    }
    \resizebox{\columnwidth}{!}{%
    \begin{tabular}{l|l|c}
        \toprule
        Setting & Input formulation & DSI-S \\
        \midrule
        \multirow{4}{*}{Training-free}
        & No Trajectory & 38.5 \\
        & Raw Inputs & 40.4 \\
        & Raw Inputs + Direction Guide & 42.2 \\
        & Rule-based Summary & 49.0 \\
        \midrule
        \multirow{3}{*}{QA supervision}
        & No Trajectory & 44.6 \\
        & Rule-based Summary & 51.7 \\
        & \cellcolor{blue}\trajectoryqa (XYZ) & \cellcolor{blue}\textbf{56.7} \\
        \bottomrule
    \end{tabular}%
    }
    \label{tab:suppl_full_input_formulation}
\end{table}
\begin{figure}[!ht]
    \centering
    \includegraphics[width=0.9\columnwidth]{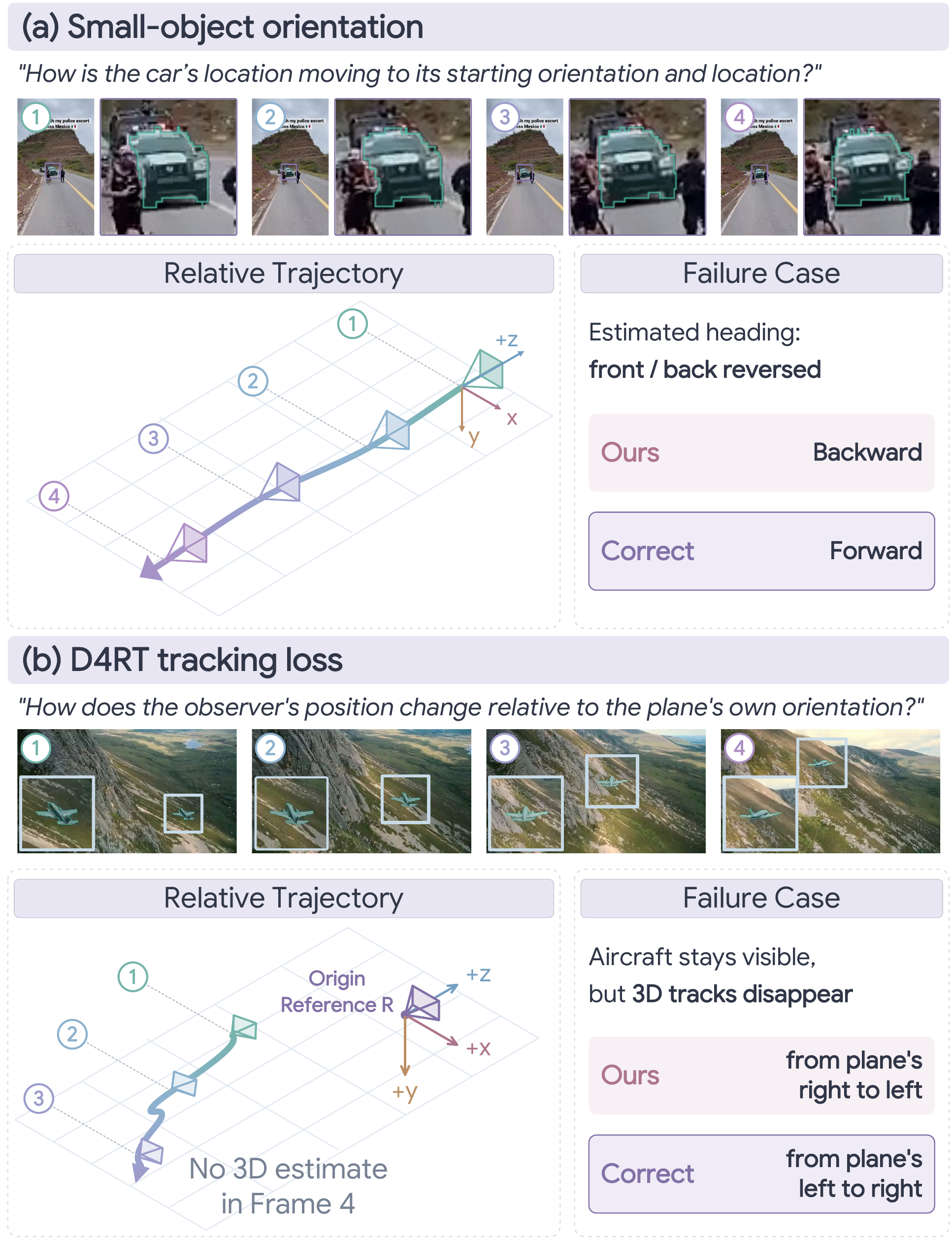}
    \caption{\textbf{Failure cases.}
    }
    \label{fig:suppl_failure}
\end{figure}

\subsection{Ablation on Input Formulations}
\label{sec:suppl_input_formulations}

Tab.~\ref{tab:suppl_full_input_formulation} examines how the representation of the same trajectory affects its use for QA.
The four training-free conditions use Qwen3.5-4B with the same 32 video frames.
\textit{No Trajectory} uses only the video and the question.
\textit{Raw Inputs} presents the 16 normalized XYZ positions ($\mathbf x_t$) as text in temporal order.
After the video input, \textit{Raw Inputs + Direction Guide} presents the XYZ sequence with the instruction ``In this relative coordinate frame, +X means right, +Y down, and +Z forward; negative signs mean the opposite directions.''
At the same position in the prompt, \textit{Rule-based Summary} reports the direction of the largest-magnitude component of the target's displacement in the question-aligned reference coordinate (e.g., \textit{``Relative displacement: forward.''}).
In both the training-free and QA-supervised settings, we insert the summary between the video and the question.

Without QA supervision, providing the XYZ sequence improves accuracy over video alone, and explaining the axes yields a further gain.
The rule-based summary performs best in this setting, suggesting that an explicit direction label makes the trajectory easier to interpret.
With QA supervision, \trajectoryqa achieves higher accuracy using the ordered XYZ positions than the summary-conditioned model, suggesting that the model learns to use 3D trajectories beyond the dominant direction of displacement.

\section{Additional Qualitative Results}
\label{sec:suppl_qual}

\subsection{Motion under Dynamic and Static References}
\label{sec:suppl_qual_reference_modes}

\begin{figure*}[!t]
    \centering
    \includegraphics[width=\textwidth]{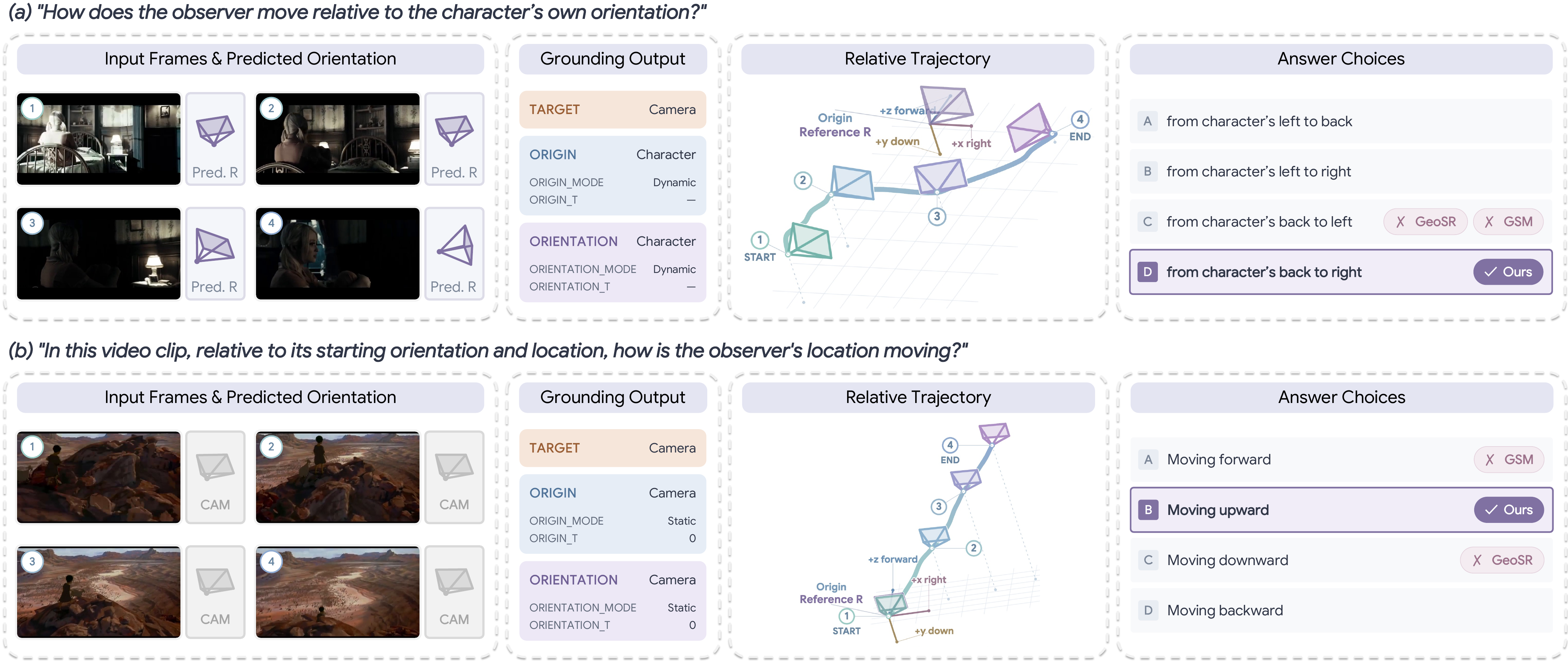}
    \caption{\textbf{Motion under dynamic and fixed references.}
    (a) the camera moves from behind the character to the character's right in the character's current frame.
    (b) the camera moves upward relative to its initial pose.
    }
    \label{fig:suppl_qual}
\end{figure*}

In both examples in Fig.~\ref{fig:suppl_qual}, the camera is the target, but the questions specify different origins and axes.
The first uses a \texttt{Dynamic} body reference: the origin follows the character, and the axes turn with the character's body.
In this frame, the observer moves from behind the character to the character's right.
The second uses a \texttt{Static} reference anchored to the camera's initial position and orientation.
The vertical component of the resulting trajectory shows that the camera moves upward relative to its starting pose.

\subsection{Question-aligned Perspective Grounding}
\label{sec:suppl_qual_perspective}

\begin{figure*}[!t]
    \centering
    \includegraphics[width=0.8\textwidth]{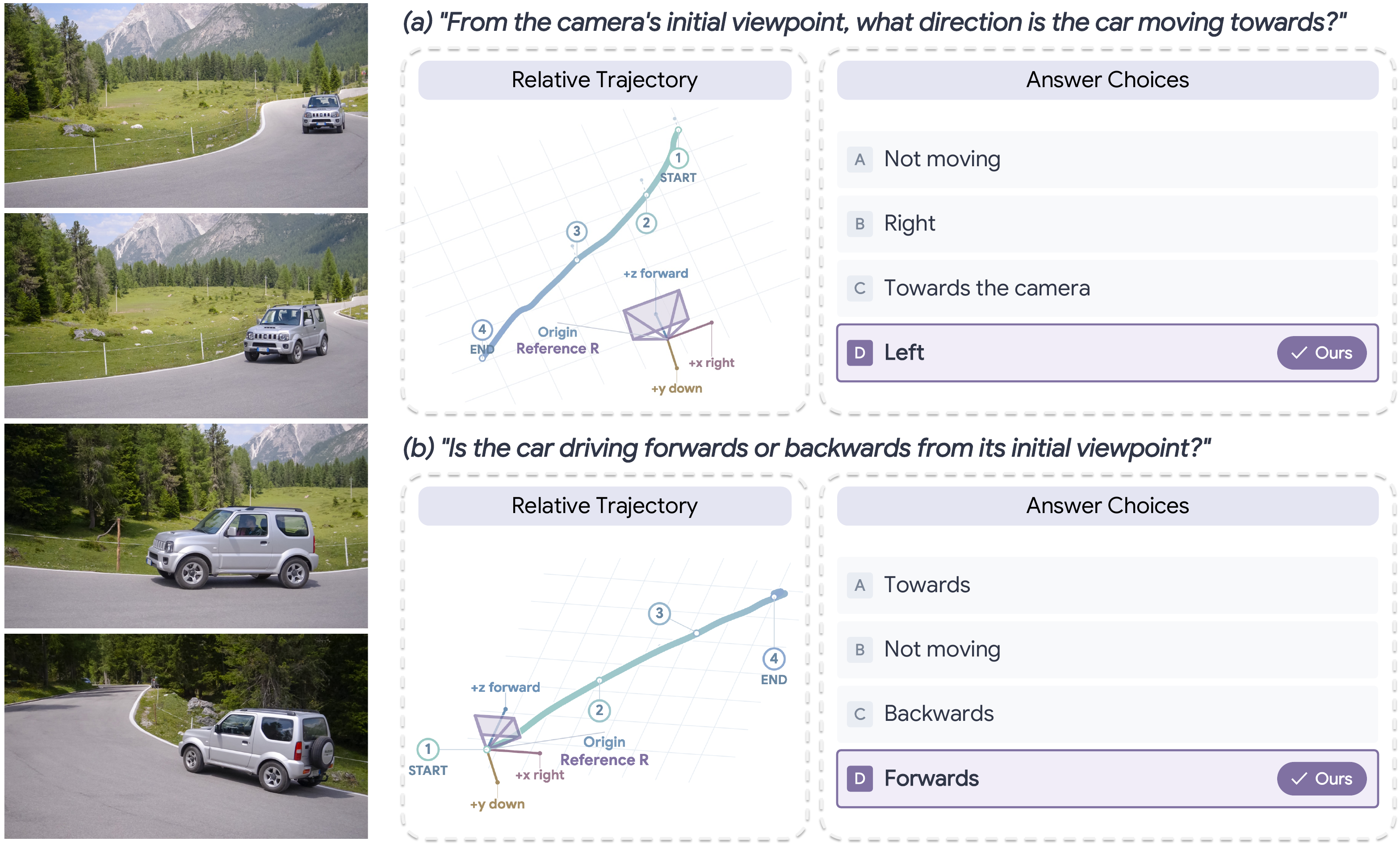}
    \caption{
    \textbf{Two perspectives on the same motion.}
    Each question determines the reference frame in which the car's trajectory is expressed.
    The car moves left in the camera's initial frame (a) and forward in its own frame (b).
    Frames and questions are sampled for illustrative purpose.
    }
    \label{fig:suppl_qual_perspective}
\end{figure*}

Fig.~\ref{fig:suppl_qual_perspective} shows how two questions about the same car's motion specify different reference frames.
For the first question, \groundingmodule uses the camera's perspective, and the resulting trajectory shows leftward motion.
For the second, it uses the car's own orientation, and the resulting trajectory shows forward motion.

\subsection{Motion Reasoning under Spatiotemporal Transformations}
\label{sec:suppl_qual_transformations}

\begin{figure*}[!t]
    \centering
    \includegraphics[width=\textwidth]{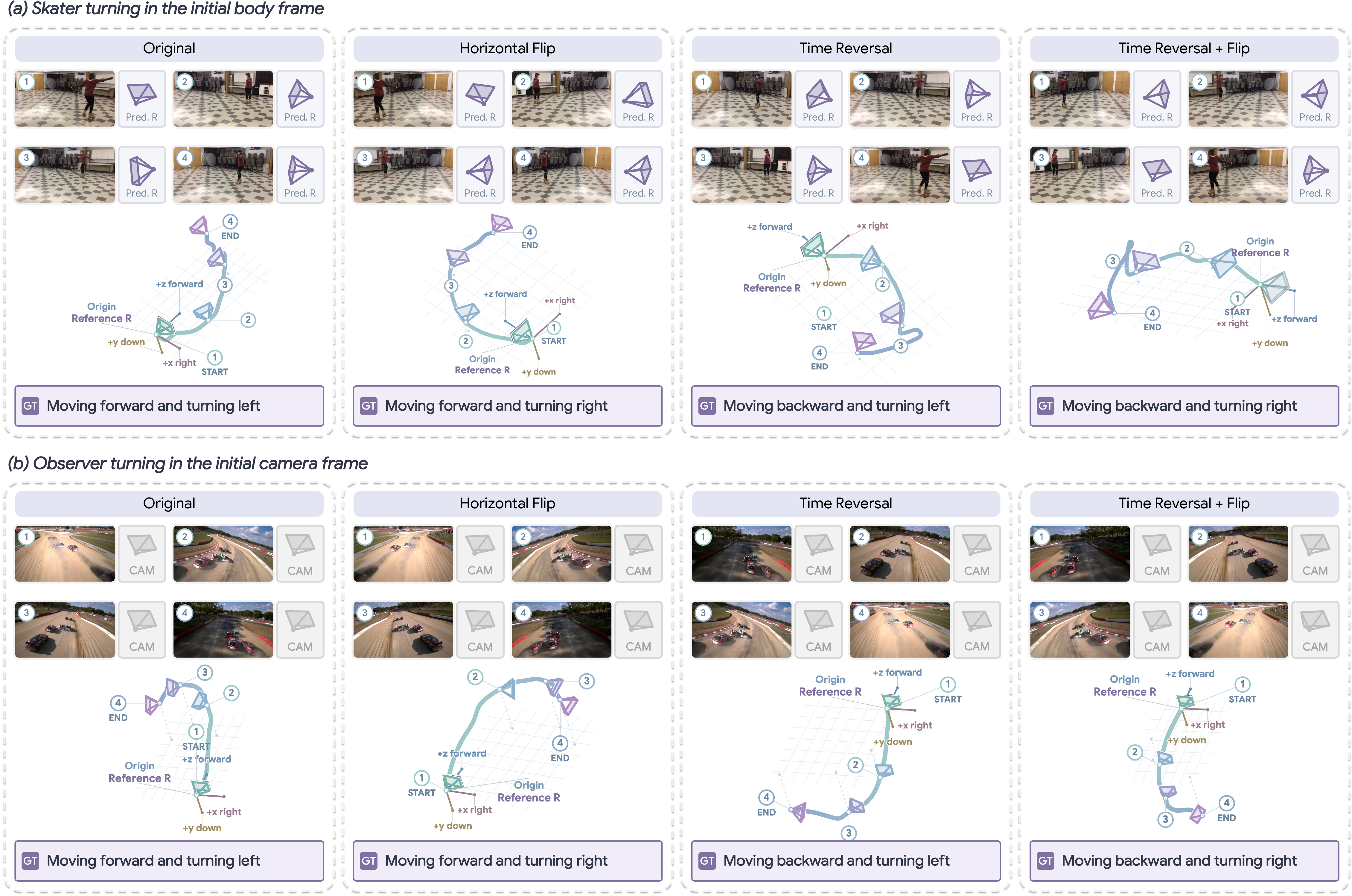}
    \caption{\textbf{Motion reasoning under horizontal flips and temporal reversals.}
    For both the skater and the observer, \ours predicts a trajectory independently for each of the four video variants and correctly describes the resulting motion.
    For all eight inputs, the predicted answer matches the ground-truth answer shown below the trajectory.
    }
    \label{fig:suppl_qual_robustness_visual}
\end{figure*}

Fig.~\ref{fig:suppl_qual_robustness_visual} shows two turning sequences from DSI-S, one with the skater as the target and one with the observer as the target.
We compare each original sequence with its horizontally flipped, temporally reversed, and flipped-and-reversed variants.
In these examples, mirroring exchanges left and right turns, while reversing the frame order changes whether the target travels forward or backward.
The independently predicted trajectories reflect these changes, and \ours correctly describes the motion in all four variants of each sequence.

\subsection{Interpreting Motion in Dynamic Scenes}
\label{sec:suppl_qual_dynamic_scenes}

\begin{figure*}[!t]
    \centering
    \includegraphics[width=\textwidth]{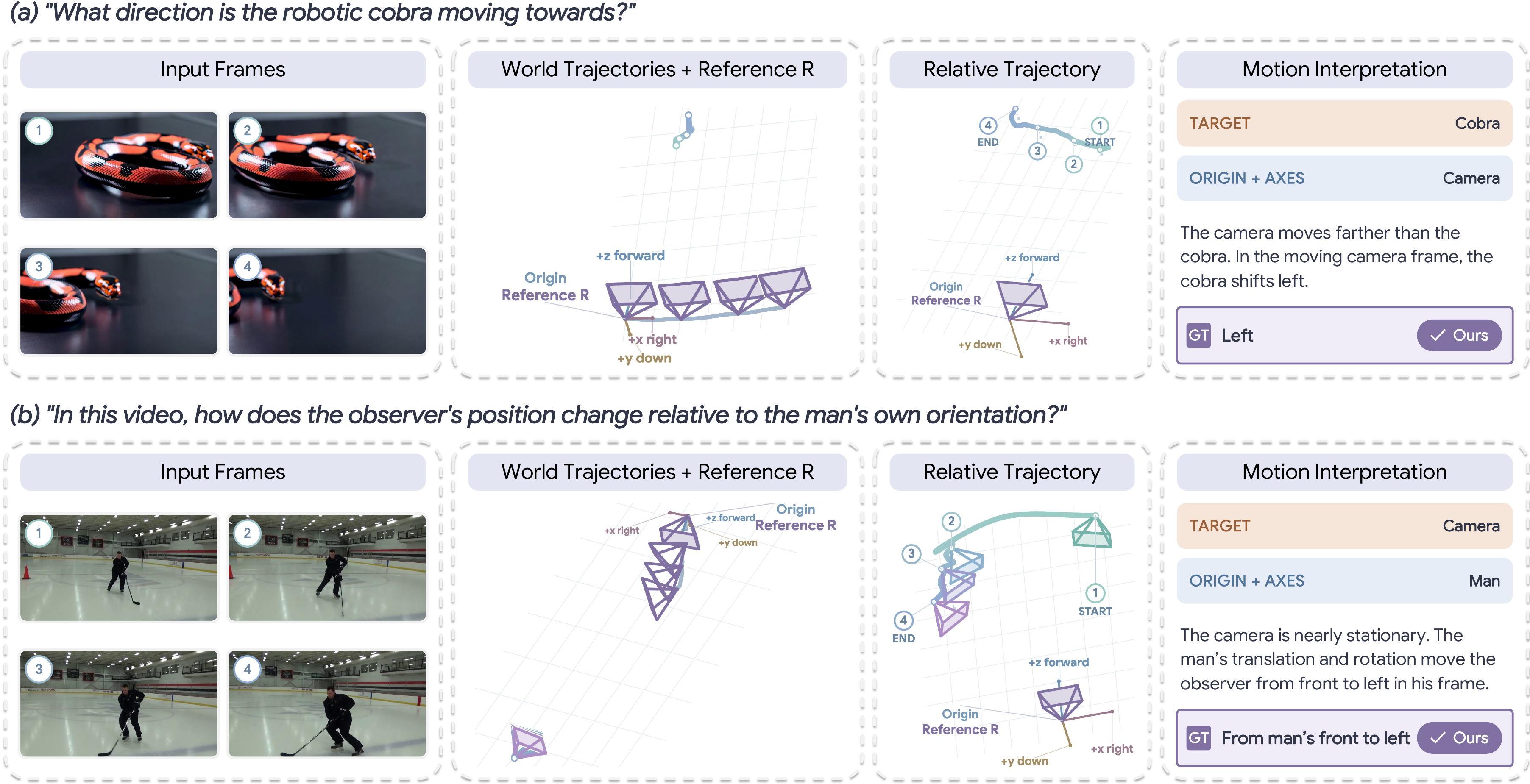}
    \caption{\textbf{World and relative trajectories under a moving reference.}
    The world trajectories show how the target and reference move through the scene.
    The relative trajectories show the cobra's motion in the camera frame and the observer's motion in the man's body frame.
    }
    \label{fig:suppl_qual_world_relative}
\end{figure*}

Fig.~\ref{fig:suppl_qual_world_relative} shows why the motion of the reference matters even when the target's world trajectory is known.
In the first example, the camera travels farther than the cobra. Expressing the cobra's position relative to the moving camera reveals its leftward displacement in the camera frame.
In the second, the observer remains nearly stationary in world coordinates. As the man moves and turns, however, the observer's position in his body frame changes from in front of him to his left.
Here, the change in the observer's relative position arises primarily from the motion of the reference itself.

\subsection{Robustness to Predicted Geometry}
\label{sec:suppl_qual_predicted_geometry}

\begin{figure*}[!t]
    \centering
    \includegraphics[width=\textwidth]{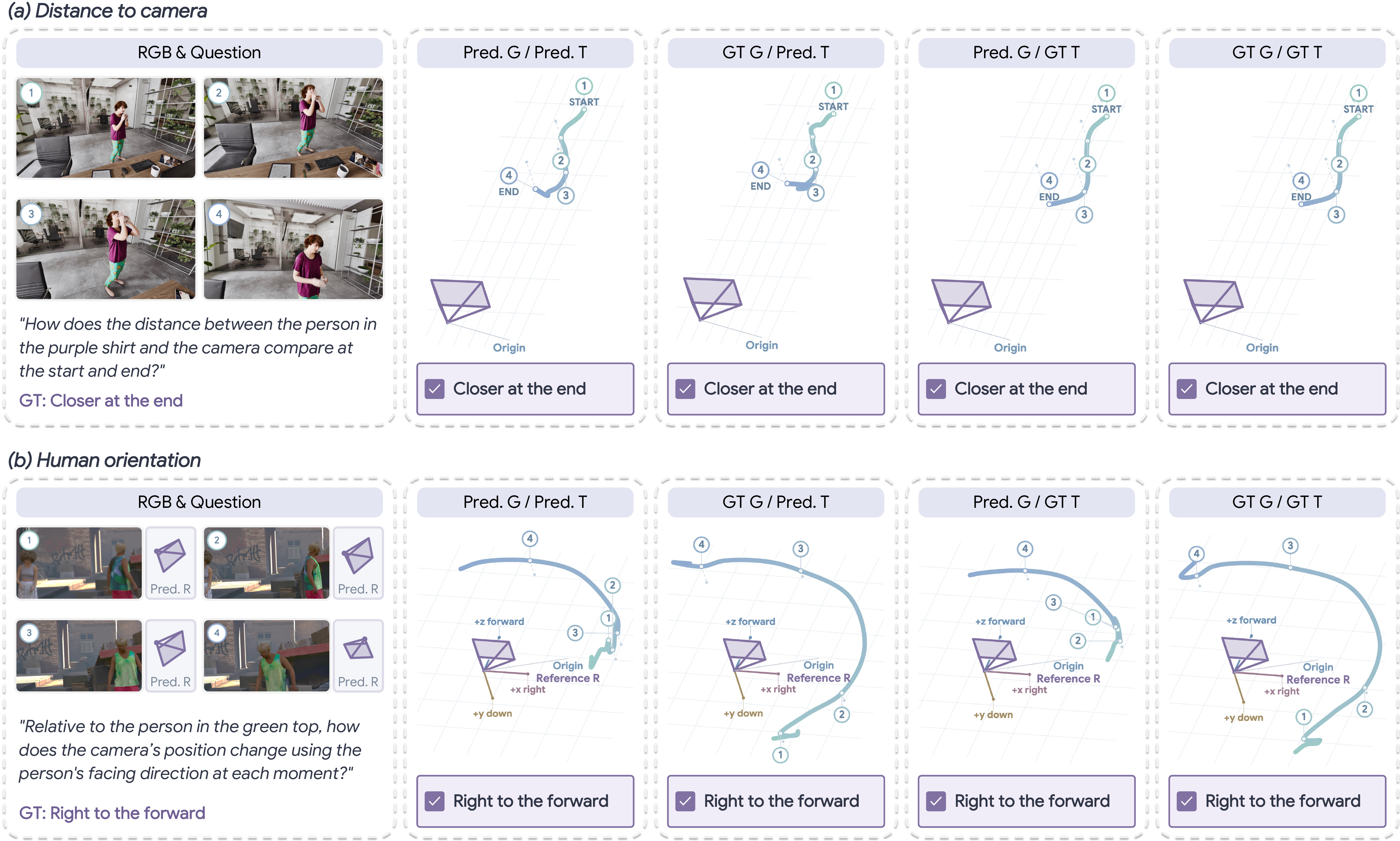}
    \caption{\textbf{Answer stability under predicted and ground-truth geometry.}
    Grounding (G) and 3D trajectories (T) are varied independently.
    All four combinations yield the correct answer for both the change in distance to the camera and the camera's motion relative to the person.
    }
    \label{fig:suppl_qual_robustness_geometry}
\end{figure*}

In Fig.~\ref{fig:suppl_qual_robustness_geometry}, we hold the video input and QA model fixed and independently vary whether the grounding and 3D trajectories come from predictions or ground truth.
For the first question, the four resulting relative trajectories differ in their coordinates but agree on how the distance to the camera changes.
For the second, they preserve the direction of camera motion relative to the person's changing orientation.
These question-relevant relations support the same correct answer in all four settings for each example, including when both grounding and trajectories are predicted.

\section{Limitations and Future Work}
\label{sec:suppl_limitations}

Fig.~\ref{fig:suppl_failure} illustrates two challenging examples.
In (a), the distant vehicle occupies only a few pixels, making its front difficult to distinguish from its rear.
As a result, \ours confuses forward and backward motion in the vehicle’s reference frame.
In (b), D4RT provides no 3D track for the aircraft in the later frames, even though it remains visible.
The QA model therefore receives only the initial portion of its relative trajectory, thus leading to the wrong answer.
Future work could improve the reliability of question-aligned relative trajectories through better recognition of small objects by the MLLM and more robust 3D tracking.

\clearpage


\FloatBarrier

{
    \small
    \bibliographystyle{ieeenat_fullname}
    \bibliography{main}

@String(CVPR= {IEEE Conf. Comput. Vis. Pattern Recog.})

@String(ICCV= {Int. Conf. Comput. Vis.})

@String(CVPR  = {CVPR})

@String(ICCV  = {ICCV})

@inproceedings{VLM4D,
  title={Vlm4d: Towards spatiotemporal awareness in vision language models},
  author={Zhou, Shijie and Vilesov, Alexander and He, Xuehai and Wan, Ziyu and Zhang, Shuwang and Nagachandra, Aditya and Chang, Di and Chen, Dongdong and Wang, Xin Eric and Kadambi, Achuta},
  booktitle={2025 IEEE/CVF International Conference on Computer Vision (ICCV)},
  pages={8600--8612},
  year={2025},
  organization={IEEE}
}

@article{DSI-Bench,
  title={Dsi-bench: A benchmark for dynamic spatial intelligence},
  author={Zhang, Ziang and Wang, Zehan and Zhang, Guanghao and Dai, Weilong and Xia, Yan and Yan, Ziang and Hong, Minjie and Zhao, Zhou},
  journal={arXiv preprint arXiv:2510.18873},
  year={2025}
}

@article{MLLM-4D,
  title={Mllm-4d: Towards visual-based spatial-temporal intelligence},
  author={Yin, Xingyilang and Li, Chengzhengxu and Chang, Jiahao and Pun, Chi-Man and Cun, Xiaodong},
  journal={arXiv preprint arXiv:2603.00515},
  year={2026}
}

@article{4DP-QA,
  title={4dp-qa: Scalable qa for 4d perception in vision language models},
  author={Cho, Seokju and Badki, Abhishek and Su, Hang and Jiang, Jindong and Zeng, Ziyao and Kim, Seungryong and Liu, Sifei and Gallo, Orazio},
  journal={arXiv preprint arXiv:2606.11568},
  year={2026}
}

@inproceedings{DSR-Suite,
  title={Learning to reason in 4d: Dynamic spatial understanding for vision language models},
  author={Zhou, Shengchao and Chen, Yuxin and Ge, Yuying and Huang, Wei and Lin, Jiehong and Shan, Ying and Qi, Xiaojuan},
  booktitle={Proceedings of the IEEE/CVF Conference on Computer Vision and Pattern Recognition},
  pages={9637--9646},
  year={2026}
}

@inproceedings{MASS,
  title={Mass: Motion-aware spatial-temporal grounding for physics reasoning and comprehension in vision-language models},
  author={Wu, Xiyang and Li, Zongxia and Jin, Jihui and KV, Gouthaman and Raj, Vishnu and Sinha, Nilotpal and Chen, Jingxi and Du, Fan and Manocha, Dinesh},
  booktitle={Proceedings of the IEEE/CVF Conference on Computer Vision and Pattern Recognition},
  pages={9433--9443},
  year={2026}
}

@inproceedings{GeoSR,
  title={Make geometry matter for spatial reasoning},
  author={Zhang, Shihua and Shen, Qiuhong and Wang, Shizun and Pan, Tianbo and Wang, Xinchao},
  booktitle={European Conference on Computer Vision},
  pages={231--249},
  year={2026},
  organization={Springer}
}

@article{DynThinker,
  title={DynThinker: Unifying Static 3D and Dynamic 4D Spatial Reasoning},
  author={Cao, Qihang and Li, Haoyuan and Guo, Zihan and Gao, Sensen and Gao, Zihui and Zhang, Huixin and He, Fan and Han, Jianhua and Xu, Hang and Liang, Xiaodan and others},
  journal={arXiv preprint arXiv:2610.20598},
  year={2026}
}

@inproceedings{DynTrace,
  title={DynTrace: Tracking Dynamic Object Evidence for 4D Spatio-Temporal Reasoning in MLLMs},
  author={Gao, Rongxin and Huang, Yuzhi and Liu, Dongxuan and Li, Chu and Wang, Zhenye and Wu, Jie and Xie, Shuzhao and Jiang, Jingyan and Ding, Xinghao and Tu, Xiaotong and others},
  booktitle={Proceedings of the 34th ACM International Conference on Multimedia},
  pages={2246--2255},
  year={2026}
}

@inproceedings{GCA,
  title={Geometrically-constrained agent for spatial reasoning},
  author={Chen, Zeren and Lu, Xiaoya and Zheng, Zhijie and Li, Pengrui and He, Lehan and Zhou, Yijin and Shao, Jing and Zhuang, Bohan and Sheng, Lu},
  booktitle={Proceedings of the IEEE/CVF Conference on Computer Vision and Pattern Recognition},
  pages={38689--38699},
  year={2026}
}

@inproceedings{SpatialVLM,
  title={Spatialvlm: Endowing vision-language models with spatial reasoning capabilities},
  author={Chen, Boyuan and Xu, Zhuo and Kirmani, Sean and Ichter, Brain and Sadigh, Dorsa and Guibas, Leonidas and Xia, Fei},
  booktitle={Proceedings of the IEEE/CVF conference on computer vision and pattern recognition},
  pages={14455--14465},
  year={2024}
}

@inproceedings{VSI-Bench,
  title={Thinking in space: How multimodal large language models see, remember, and recall spaces},
  author={Yang, Jihan and Yang, Shusheng and Gupta, Anjali W and Han, Rilyn and Fei-Fei, Li and Xie, Saining},
  booktitle={2025 IEEE/CVF Conference on Computer Vision and Pattern Recognition (CVPR)},
  pages={10632--10643},
  year={2025},
  organization={IEEE}
}

@inproceedings{MindCube,
  title={Spatial mental modeling from limited views},
  author={Yin, Baiqiao and Wang, Qineng and Zhang, Pingyue and Zhang, Jianshu and Wang, Kangrui and Wang, Zihan and Zhang, Jieyu and Chandrasegaran, Keshigeyan and Liu, Han and Krishna, Ranjay and others},
  booktitle={Structural Priors for Vision Workshop at ICCV'25},
  year={2025}
}

@article{Dyn-Bench,
  title={Thinking in dynamics: How multimodal large language models perceive, track, and reason dynamics in physical 4d world},
  author={Huang, Yuzhi and Wen, Kairun and Gao, Rongxin and Liu, Dongxuan and Lou, Yibin and Wu, Jie and Xu, Jing and Zhang, Jian and Yang, Zheng and Lin, Yunlong and others},
  journal={arXiv preprint arXiv:2603.12746},
  year={2026}
}

@article{4DThinker,
  title={4DThinker: Thinking with 4D Imagery for Dynamic Spatial Understanding},
  author={Chen, Zhangquan and Zhang, Manyuan and Yu, Xinlei and An, Xiang and Li, Bo and Xie, Xin and Wang, ZiDong and Sun, Mingze and Chen, Shuang and Li, Hongyu and others},
  journal={arXiv preprint arXiv:2605.05997},
  year={2026}
}

@article{VG-LLM,
  title={Learning from videos for 3d world: Enhancing mllms with 3d vision geometry priors},
  author={Zheng, Duo and Li, Yanyang and Wang, Liwei and others},
  journal={Advances in neural information processing systems},
  volume={38},
  pages={20560--20586},
  year={2026}
}

@article{Spatial-MLLM,
  title={Spatial-mllm: Boosting mllm capabilities in visual-based spatial intelligence},
  author={Wu, Diankun and Liu, Fangfu and Hung, Yi-Hsin and Duan, Yueqi},
  journal={Advances in neural information processing systems},
  volume={38},
  pages={13569--13597},
  year={2026}
}

@inproceedings{VLM-3R,
  title={Vlm-3r: Vision-language models augmented with instruction-aligned 3d reconstruction},
  author={Fan, Zhiwen and Zhang, Jian and Li, Renjie and Zhang, Junge and Chen, Runjin and Hu, Hezhen and Wang, Kevin and Wang, Peihao and Qu, Huaizhi and Zhou, Shijie and others},
  booktitle={Proceedings of the IEEE/CVF conference on computer vision and pattern recognition},
  pages={31054--31065},
  year={2026}
}

@article{GeoThinker,
  title={Thinking with geometry: Active geometry integration for spatial reasoning},
  author={Li, Haoyuan and Cao, Qihang and Tang, Tao and Xiang, Kun and Guo, Zihan and Han, Jianhua and Bian, JiaWang and Xu, Hang and Liang, Xiaodan},
  journal={arXiv preprint arXiv:2602.06037},
  year={2026}
}

@article{SpatialStack,
  title={Spatialstack: Layered geometry-language fusion for 3d vlm spatial reasoning},
  author={Zhang, Jian and Zhou, Shijie and Liu, Bangya and Kadambi, Achuta and Fan, Zhiwen},
  journal={arXiv preprint arXiv:2603.27437},
  year={2026}
}

@article{Map2Thought,
  title={Map2thought: Explicit 3d spatial reasoning via metric cognitive maps},
  author={Gao, Xiangjun and Zhang, Zhensong and Chen, Dave Zhenyu and Xu, Songcen and Quan, Long and P{\'e}rez-Pellitero, Eduardo and Jang, Youngkyoon},
  journal={arXiv preprint arXiv:2601.11442},
  year={2026}
}

@inproceedings{APC,
  title={Perspective-aware reasoning in vision-language models via mental imagery simulation},
  author={Lee, Phillip Y and Je, Jihyeon and Park, Chanho and Uy, Mikaela Angelina and Guibas, Leonidas and Sung, Minhyuk},
  booktitle={Proceedings of the IEEE/CVF international conference on computer vision},
  pages={9241--9251},
  year={2025}
}

@article{LeRF,
  title={LeRF: Learning Reference Coordinate Frames for Perspective Taking Reasoning},
  author={Xiao, Bang and Jia, Wenqi and Kara, Ozgur and Shen, Tiancheng and Yang, Yibo and Lai, Bolin and Kim, Junho and Rehg, James Matthew},
  journal={arXiv preprint arXiv:2609.36219},
  year={2026}
}

@inproceedings{D4RT,
  title={Efficiently reconstructing dynamic scenes one d4rt at a time},
  author={Zhang, Chuhan and Le Moing, Guillaume and Koppula, Skanda and Rocco, Ignacio and Momeni, Liliane and Xie, Junyu and Sun, Shuyang and Sukthankar, Rahul and Barral, Jo{\"e}lle K and Hadsell, Raia and others},
  booktitle={Proceedings of the IEEE/CVF Conference on Computer Vision and Pattern Recognition},
  pages={7382--7392},
  year={2026}
}

@inproceedings{LISA,
  title={Lisa: Reasoning segmentation via large language model},
  author={Lai, Xin and Tian, Zhuotao and Chen, Yukang and Li, Yanwei and Yuan, Yuhui and Liu, Shu and Jia, Jiaya},
  booktitle={2024 IEEE/CVF Conference on Computer Vision and Pattern Recognition (CVPR)},
  pages={9579--9589},
  year={2024},
  organization={IEEE}
}

@inproceedings{SAM2,
  title={Sam 2: Segment anything in images and videos},
  author={Ravi, Nikhila and Gabeur, Valentin and Hu, Yuan-Ting and Hu, Ronghang and Ryali, Chaitanya and Ma, Tengyu and Khedr, Haitham and R{\"a}dle, Roman and Rolland, Chloe and Gustafson, Laura and others},
  booktitle={International Conference on Learning Representations},
  volume={2025},
  pages={28085--28128},
  year={2025}
}

@inproceedings{zhou2019continuity,
  title={On the continuity of rotation representations in neural networks},
  author={Zhou, Yi and Barnes, Connelly and Lu, Jingwan and Yang, Jimei and Li, Hao},
  booktitle={2019 IEEE/CVF Conference on Computer Vision and Pattern Recognition (CVPR)},
  pages={5738--5746},
  year={2019},
  organization={IEEE}
}

@article{LoRA,
  title={Lora: Low-rank adaptation of large language models},
  author={Hu, Edward J and Shen, Yelong and Wallis, Phillip and Allen-Zhu, Zeyuan and Li, Yuanzhi and Wang, Shean and Wang, Lu and Chen, Weizhu},
  journal={arXiv preprint arXiv:2106.09685},
  year={2021}
}

@article{Qwen3,
  title={Qwen3-vl technical report},
  author={Bai, Shuai and Cai, Yuxuan and Chen, Ruizhe and Chen, Keqin and Chen, Xionghui and Cheng, Zesen and Deng, Lianghao and Ding, Wei and Gao, Chang and Ge, Chunjiang and others},
  journal={arXiv preprint arXiv:2511.21631},
  year={2025}
}

@misc{Qwen3.5,
    title  = {{Qwen3.5}: Towards Native Multimodal Agents},
    author = {{Qwen Team}},
    month  = {February},
    year   = {2026},
    url    = {https://qwen.ai/blog?id=qwen3.5}
}

@inproceedings{BEDLAM2,
  title={{BEDLAM}2.0: Synthetic humans and cameras in motion},
  author={Joachim Tesch and Giorgio Becherini and Prerana Achar and Anastasios Yiannakidis and Muhammed Kocabas and Priyanka Patel and Michael J. Black},
  booktitle={The Thirty-ninth Annual Conference on Neural Information Processing Systems Datasets and Benchmarks Track},
  year={2025}
}

@inproceedings{Koala-36M,
  title={Koala-36m: A large-scale video dataset improving consistency between fine-grained conditions and video content},
  author={Wang, Qiuheng and Shi, Yukai and Ou, Jiarong and Chen, Rui and Lin, Ke and Wang, Jiahao and Jiang, Boyuan and Yang, Haotian and Zheng, Mingwu and Tao, Xin and others},
  booktitle={2025 IEEE/CVF Conference on Computer Vision and Pattern Recognition (CVPR)},
  pages={8428--8437},
  year={2025},
  organization={IEEE}
}

@misc{GPT-5.6-Sol,
  author       = {{OpenAI}},
  title        = {{GPT-5.6 Sol}},
  year         = {2026},
  howpublished = {\url{https://developers.openai.com/api/docs/models/gpt-5.6-sol}},
  note         = {OpenAI API model documentation. Accessed: 2026-09-18}
}

@article{GPT-5,
  title={Openai gpt-5 system card},
  author={Singh, Aaditya and Fry, Adam and Perelman, Adam and Tart, Adam and Ganesh, Adi and El-Kishky, Ahmed and McLaughlin, Aidan and Low, Aiden and Ostrow, AJ and Ananthram, Akhila and others},
  journal={arXiv preprint arXiv:2601.03267},
  year={2025}
}

@article{Gemini2.5-Pro,
  title={Gemini 2.5: Pushing the frontier with advanced reasoning, multimodality, long context, and next generation agentic capabilities},
  author={Comanici, Gheorghe and Bieber, Eric and Schaekermann, Mike and Pasupat, Ice and Sachdeva, Noveen and Dhillon, Inderjit and Blistein, Marcel and Ram, Ori and Zhang, Dan and Rosen, Evan and others},
  journal={arXiv preprint arXiv:2507.06261},
  year={2025}
}

@article{Sa2VA,
  title={Sa2va: Marrying sam2 with llava for dense grounded understanding of images and videos},
  author={Yuan, Haobo and Li, Xiangtai and Zhang, Tao and Sun, Yueyi and Huang, Zilong and Xu, Shilin and Ji, Shunping and Tong, Yunhai and Qi, Lu and Feng, Jiashi and others},
  journal={arXiv preprint arXiv:2501.04001},
  year={2025}
}

@inproceedings{DecAF,
  title={Decomposed attention fusion in MLLMs for training-free video reasoning segmentation},
  author={Han, Su Ho and Hyun, Jeongseok and Lee, Pilhyeon and Shim, Minho and Wee, Dongyoon and Kim, Seon Joo},
  booktitle={International Conference on Learning Representations},
  volume={2026},
  pages={28342--28370},
  year={2026}
}
}

\end{document}